\documentclass[final,5p,times,twocolumn]{elsarticle}

\usepackage{amsmath,amssymb}
\usepackage{booktabs}
\usepackage{multirow}
\usepackage{graphicx}
\usepackage{hyperref}
\usepackage{xcolor}
\usepackage{placeins}

\begin{document}

\begin{frontmatter}

\title{Semantic-Guided Local--Global Multi-Instance Fusion for Label-Efficient 3D Chest CT Diagnosis}

\author[1]{Kai Hu\corref{cor1}}
\ead{hukai\_wlw@jiangnan.edu.cn}
\cortext[cor1]{Corresponding author}
\author[2]{Ruying Zhu}
\affiliation[1]{organization={School of Automation and Intelligent Science, Jiangnan University, and Key Laboratory of Light Industry Process, Jiangnan University},addressline={Wuxi 214122, China}}
\affiliation[2]{organization={Department of Internal Medicine, Xin'an Street Community Health Service Center of Xinwu District},addressline={Wuxi 214028, China}}

\begin{abstract}
Label-efficient diagnosis from 3D volumetric chest computed tomography (CT) remains challenging under scarce patient-level annotations, particularly for multi-label abnormality screening. Purely visual multiple instance learning (MIL) methods overfit when labeled scans are limited, while existing vision-language model (VLM) adapters operate on whole-slice \texttt{[CLS]} embeddings and blur small focal lesions. Moreover, training volumetric vision-language alignment from scratch on small or medium-sized clinical cohorts often yields unstable gains. We propose \textbf{Local--Global Concept MIL}, a fixed medical text prior-guided local--global visual feature fusion framework built upon a frozen biomedical VLM (\texttt{BiomedCLIP}). Rather than requiring patient-specific clinical reports, our method uses fixed, class-specific positive and negative medical concept prompts to query $14 \times 14$ spatial patch tokens across all volumetric slices ($S \times 196$ patches per scan), and fuses the resulting local concept representations and contrast scores with slice-level global semantic priors and lightweight visual residuals. Across 15 paired few-shot runs (3 subset seeds $\times$ 5 folds, where each fold splits the $3{,}000$ training patients into a $2{,}400$-patient training pool and a $600$-patient labeled validation fold for checkpoint and threshold selection) on \textbf{CT-RATE} (18 thoracic abnormalities, $N_{\mathrm{eval}}=1{,}304$ unique patients from the patient-deduplicated official validation split), our method achieves the highest Macro-AUC ($0.7206 \pm 0.0088$ at $2\% = 48$ patients; $0.7381 \pm 0.0097$ at $5\% = 120$ patients), mAP ($0.3792$ and $0.4041$), and validation-tuned Macro-F1 ($0.4217$ and $0.4393$) among all MIL and VLM-adapter baselines. Isolated local-branch ablations fixing the real medical global prior show that true $14 \times 14$ concept querying outperforms global-only fusion ($14/15$ runs at $2\%$, $11/15$ at $5\%$), norm-matched random local queries ($15/15$ at $2\%$, $13/15$ at $5\%$), mismatched medical queries ($15/15$ at both budgets), and true $14 \times 14$ uniform patch pooling ($15/15$ at $2\%$, $14/15$ at $5\%$), while masking the local branch in trained checkpoints reduces test AUC by $0.0165$ ($1.65$ AUC points) at $2\%$ and $0.0197$ ($1.97$ AUC points) at $5\%$. On \textbf{COVID-CT} ($N=372$), our method ranks first in AUC and mAP at $5\%$ ($11$ patients/fold: $\mathrm{AUC}=0.7918$, $\mathrm{mAP}=0.6464$). Under a pre-selected configuration on a held-out \textbf{STOIC2021} validation cohort ($N=397/400$), our method achieves the highest single-run mean AUC at $5\%$ ($15$ patients: $0.6904$, $5/5$ wins vs.\ \texttt{global\_only}, ensemble paired 95\% CI $[+0.0034, +0.0279]$), ranks first in single-run AUC ($0.6972$) and mAP ($0.7554$) at $10\%$ ($30$ patients), and achieves the highest Balanced Accuracy and Specificity at the $0.5$ operating point across all budgets among methods with thresholded metrics reported. We also transparently document the sample-efficiency crossover where pure-image MIL catches up on single binary tasks once $\ge 23\text{--}60$ labeled scans are available.
\end{abstract}


\end{frontmatter}

\section{Introduction}

Three-dimensional chest computed tomography (CT) is a cornerstone of thoracic disease screening, triage, and longitudinal follow-up, yet curating large, expert-annotated volumetric cohorts remains prohibitively expensive. In clinical practice, a single chest CT volume frequently exhibits multiple co-occurring abnormalities spanning vastly different spatial scales---from global structural changes such as cardiomegaly and diffuse emphysema to small focal lesions such as pulmonary nodules, localized pleural effusions, or pericardial fluid. Formulating each 3D CT scan as a bag of 2D axial slices under Multiple Instance Learning (MIL) avoids costly slice- or voxel-level labeling, and classical or modern MIL aggregators---such as Attention-Based MIL (\texttt{ABMIL})~\cite{ilse2018abmil}, Transformer-based MIL~\cite{shao2021transmil}, and dual-stream MIL (\texttt{DSMIL})~\cite{li2021dsmil}---achieve strong accuracy when hundreds or thousands of labeled scans are available. Under low annotation budgets (e.g., 11 to 120 labeled patients), however, purely visual MIL heads must learn both instance selection and disease discrimination from scratch. In sparse multi-label cohorts such as CT-RATE (18 thoracic abnormalities), rare findings may appear in only 1--3 training bags at $2\%$ ($48$ patients), causing purely visual aggregators to overfit background anatomy or collapse toward majority classes.

Pretrained biomedical Vision-Language Models (VLMs) such as \texttt{BiomedCLIP}~\cite{zhang2025biomedclip} offer strong zero-shot alignment between medical images and clinical terminology learned from 15 million biomedical figure--caption pairs (\texttt{PMC-15M}). While volumetric foundation models such as \texttt{CT-CLIP}~\cite{hamamci2024ctrate} and \texttt{Merlin}~\cite{blankemeier2024merlin} align 3D CT encoders directly with radiology reports, training or fine-tuning volumetric image--text alignment from scratch on small or medium-sized clinical cohorts often lacks sufficient image--text diversity to yield stable gains; moreover, evaluating \texttt{CT-CLIP} as a few-shot backbone on CT-RATE would violate label-scarcity assumptions because \texttt{CT-CLIP} was pretrained on the full CT-RATE training corpus and paired reports. Conversely, lightweight VLM adaptation methods (\texttt{CLIP-Adapter}~\cite{gao2024clipadapter}, \texttt{Tip-Adapter-F}~\cite{zhang2022tipadapter}) freeze a general 2D biomedical backbone and adapt only compact heads or key--value caches. Yet directly transferring these global adapters to bags of 2D axial CT slices by pooling whole-slice \texttt{[CLS]} embeddings suffers from a fundamental structural mismatch: focal thoracic abnormalities occupy only a small fraction of an axial slice and only a subset of slices in the volume, so whole-slice \texttt{[CLS]} averaging dilutes localized pathology signals across normal lung parenchyma, mediastinum, and chest wall.

From an information fusion perspective, bridging this gap under extreme label scarcity poses three coupled challenges. First, \textbf{granularity complementarity}: holistic slice-level context and fine-grained spatial patch evidence must be fused without allowing high-capacity global features to suppress focal local cues (\textit{branch collapse}). Second, \textbf{report-free semantic guidance}: clinical deployment and retrospective benchmarks frequently lack patient-specific radiology reports at inference time, requiring fixed, class-level medical priors rather than paired per-patient text. Third, \textbf{controlled attribution and boundary characterization}: in few-shot multimodal fusion, it is essential to examine whether gains genuinely arise from medical spatial semantics rather than extra parameters, global priors alone, or variance reduction, and to identify the sample-efficiency regime where semantic priors stop outperforming pure-image MIL.

To address these challenges, we introduce \textbf{Local--Global Concept MIL}, a fixed medical text prior-guided local--global visual feature fusion framework for label-efficient 3D CT diagnosis. Crucially, our approach does \textbf{not} assume access to patient-specific radiology reports during training or inference; instead, it leverages fixed, class-specific positive and negative medical concept prompts to query $14 \times 14$ spatial patch tokens across every slice in a 2D slice-sequence bag ($S \times 196$ patches per patient). By combining slice-level global semantic priors with $14 \times 14$ concept-queried local priors and zero-initialized decoupled residual heads in logit space, the model preserves both holistic anatomical context and focal lesion sensitivity at epoch~0 while updating only $145.1$K parameters. Across multi-label CT-RATE ($48$--$120$ training patients), binary COVID-CT ($11$--$112$ patients/fold), and retrospective held-out STOIC2021 ($15$--$60$ patients), our framework consistently improves low-budget discrimination and calibration while transparently charting the crossover regime where pure-image MIL catches up on single binary tasks.

Our main contributions are summarized as follows:
\begin{enumerate}
    \item \textbf{Multi-Scale Semantic--Visual MIL Fusion:} We formulate a dual-scale MIL architecture over frozen \texttt{BiomedCLIP} representations that fuses slice-level global \texttt{[CLS]} priors with $14 \times 14$ spatial patch concept-query pooling and zero-initialized residual adaptation.
    \item \textbf{Controlled Local-Branch and Logit-Attribution Ablations:} Using matched-architecture, per-class norm-matched ablations that hold the real medical global prior fixed across all arms, we isolate the contribution of the $14 \times 14$ local semantic branch against global-only fusion, norm-matched random local queries, mismatched medical queries, and true $14 \times 14$ uniform patch pooling, corroborated by trained-checkpoint masking, 18-class per-abnormality decomposition, and four-branch logit attribution.
    \item \textbf{Multi-Cohort and Held-Out Validation:} We validate our method on \textbf{CT-RATE}~\cite{hamamci2024ctrate} (18-class multi-label, $N_{\mathrm{eval}}=1{,}304$), \textbf{COVID-CT}~\cite{rahimzadeh2021covidct} (binary 5-fold CV, $N=372$), and a held-out \textbf{STOIC2021}~\cite{revel2021stoic} validation cohort ($N=397/400$) under a pre-selected configuration, while honestly characterizing the sample-efficiency crossover against pure-image MIL and an exploratory zero-shot pre-check signal.
\end{enumerate}

\section{Related Work}

\subsection{Multiple Instance Learning for 3D Medical Imaging}
MIL treats each volumetric scan or whole-slide image (WSI) as an unordered bag of instances supervised only by bag-level labels~\cite{carbonneau2018mil,campanella2019clinical}. \texttt{ABMIL}~\cite{ilse2018abmil} introduced gated attention pooling to weight informative instances; \texttt{CLAM}~\cite{lu2021clam} added instance-level clustering constraints for data-efficient WSI classification; \texttt{TransMIL}~\cite{shao2021transmil} modeled inter-instance correlations via Nystr\"om self-attention and a \texttt{[CLS]} token; \texttt{DSMIL}~\cite{li2021dsmil} combined max-instance critical scoring with non-local bag aggregation; \texttt{HIPT}~\cite{chen2022hipt} leveraged hierarchical self-supervised Vision Transformers for multi-scale spatial aggregation; \texttt{Additive MIL}~\cite{javed2022additive} enforced additive instance-level interpretability; and \texttt{DTFD-MIL}~\cite{zhang2022dtfd} introduced double-tier feature distillation via pseudo-bags to mitigate small-sample overfitting. Despite these architectural advances, purely visual MIL aggregators lack semantic priors and remain vulnerable to overfitting when only 11 to 120 labeled patients are available, particularly in sparse multi-label chest CT diagnosis.

\subsection{Biomedical Vision-Language Foundation Models}
Contrastive pretraining on large-scale image--text corpora~\cite{radford2021clip} has motivated specialized biomedical VLMs. Early medical contrastive methods such as \texttt{ConVIRT}~\cite{zhang2022convirt} and \texttt{CheXzero}~\cite{tiu2022chexzero} demonstrated zero-shot thoracic pathology detection from paired chest X-rays and reports. \texttt{MedCLIP}~\cite{wang2022medclip} decoupled image--text pairs using semantic matching losses to exploit unpaired chest X-rays and reports, while \texttt{PubMedCLIP}~\cite{eslami2023pubmedclip} fine-tuned CLIP on PubMed medical figures for visual question answering, and \texttt{MedKLIP}~\cite{wu2023medklip} injected structured medical knowledge into radiological pretraining. \texttt{BiomedCLIP}~\cite{zhang2025biomedclip} scaled biomedical pretraining to 15 million figure--caption pairs (\texttt{PMC-15M}) using a \texttt{ViT-B/16} image encoder and \texttt{PubMedBERT-256} text encoder, achieving strong zero-shot transfer across diverse modalities. For 3D volumetric CT, \texttt{CT-CLIP}~\cite{hamamci2024ctrate} and \texttt{Merlin}~\cite{blankemeier2024merlin} pretrain 3D encoders directly against radiology reports. However, training or fine-tuning 3D contrastive alignment on small or medium-sized clinical cohorts often lacks the sample scale needed for stable generalization, motivating lightweight adaptation of frozen large-scale VLMs.

\subsection{Few-Shot VLM Adaptation}
To adapt frozen VLMs under scarce labels without catastrophic forgetting, prompt-learning methods such as \texttt{CoOp}~\cite{zhou2022coop}, \texttt{CoCoOp}~\cite{zhou2022cocoop}, and multi-modal \texttt{MaPLe}~\cite{khattak2023maple} optimize continuous context tokens, while feature-space adapters such as \texttt{CLIP-Adapter}~\cite{gao2024clipadapter}, \texttt{Tip-Adapter-F}~\cite{zhang2022tipadapter}, \texttt{TaskRes}~\cite{yu2023taskres}, and class-adaptive linear probing~\cite{silva2024closer} add lightweight bottleneck residuals, key--value caches, or prior-independent task residuals on top of global \texttt{[CLS]} features. When applied to bags of 2D axial CT slices by averaging slice-level \texttt{[CLS]} embeddings, these global-only adapters cannot isolate small focal lesions spanning only a few spatial patches in a subset of slices.

\subsection{Concept-Guided and Spatial-Textual Fusion}
Concept Bottleneck Models (\texttt{CBM})~\cite{koh2020cbm} and Label-Free CBMs~\cite{oikarinen2023lfcbm} project visual features onto interpretable concept axes defined by text prompts. In medical imaging, local--global cross-modal alignment frameworks such as \texttt{GLoRIA}~\cite{huang2021gloria} and \texttt{MGCA}~\cite{wang2022mgca} align sub-regions with radiology report tokens during pretraining, whereas gradient-based post-hoc methods such as \texttt{Grad-CAM}~\cite{selvaraju2017gradcam} highlight salient regions only after supervised training. Our \textbf{Local--Global Concept MIL} bridges few-shot VLM adaptation and spatial concept querying for 2D slice-sequence bags representing 3D CT scans: it queries $14 \times 14$ spatial patch tokens across all slices using fixed positive/negative clinical prompts, fuses local concept evidence with global slice priors and zero-initialized residuals, and isolates the intervention-based contribution of spatial concept querying. Table~\ref{tab:taxonomy} summarizes how our framework differs from existing MIL, VLM adapter, and 3D VLM families.

\begin{table*}[t]
\centering
\caption{Taxonomy comparison of MIL, VLM adaptation, and volumetric VLM families for label-efficient 3D CT diagnosis.}
\label{tab:taxonomy}
\scriptsize
\begin{tabular}{p{3.1cm}p{3.6cm}p{1.6cm}p{2.4cm}p{2.6cm}p{2.4cm}}
\toprule
Method Family & Representative Works & Semantic Prior & Spatial Patch Query & No Patient Reports & Few-Shot Stability \\
\midrule
Pure-Image MIL & ABMIL~\cite{ilse2018abmil}, TransMIL~\cite{shao2021transmil}, DSMIL~\cite{li2021dsmil} & No & No (slice-level) & Yes & Low ($<120$ pts) \\
3D Volumetric VLMs & CT-CLIP~\cite{hamamci2024ctrate}, Merlin~\cite{blankemeier2024merlin} & Yes & No (3D global) & Needs reports (pretrain) & Needs large pretraining \\
Global VLM Adapters & CLIP-Adapter~\cite{gao2024clipadapter}, Tip-Adapter-F~\cite{zhang2022tipadapter} & Yes & No (whole-slice \texttt{[CLS]}) & Yes & Moderate (blurs lesions) \\
\textbf{Local--Global Concept MIL} & \textbf{Ours} & \textbf{Yes} & \textbf{Yes ($14\times 14 \times S$)} & \textbf{Yes (fixed prompts)} & \textbf{High (48--120 pts)} \\
\bottomrule
\end{tabular}
\end{table*}

\section{Methodology}

\begin{figure*}[t]
\centering
\IfFileExists{figures/fig2_Image_7d3394c77078262d.jpeg}{%
  \includegraphics[width=0.95\textwidth]{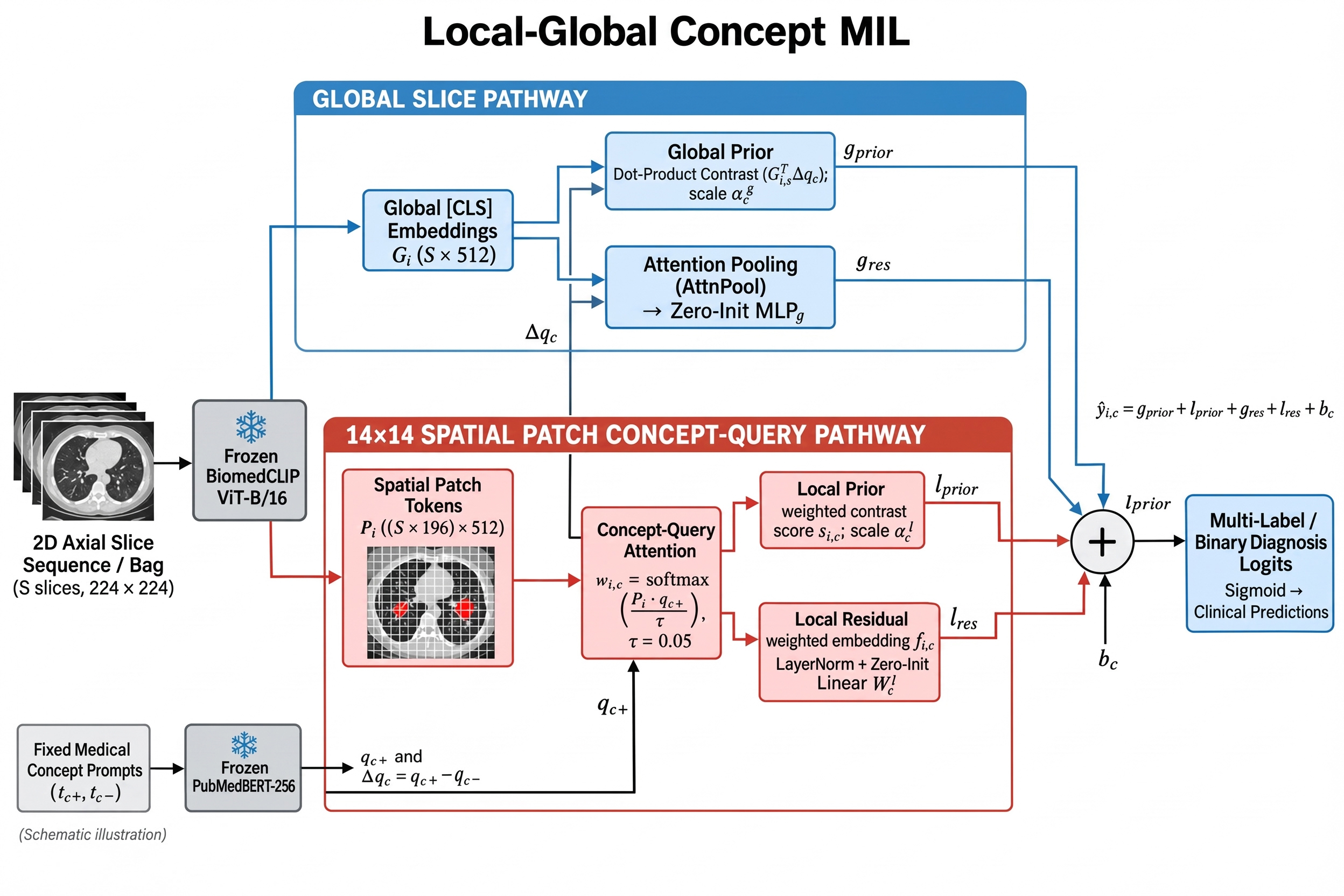}%
}{%
  \fbox{\parbox{0.92\textwidth}{\centering\vspace{1.2cm}\textit{Placeholder for Fig.~1: Overview of Local--Global Concept MIL.}\vspace{1.2cm}}}%
}
\caption{Overview of \textbf{Local--Global Concept MIL}. Frozen \texttt{BiomedCLIP} extracts slice-level global \texttt{[CLS]} embeddings $G_i$ and $14 \times 14$ spatial patch tokens $P_i$ across $S$ axial slices. Fixed medical concept prompts $(t_c^+, t_c^-)$ query $P_i$ via positive prompt $q_c^+$ (attention) and contrast direction $\Delta q_c = q_c^+ - q_c^-$ (dot-product contrast) to produce local concept embeddings $f_{i,c}$ and contrast scores $s_{i,c}$, which are fused with global priors and zero-initialized visual residuals.}
\label{fig:framework}
\end{figure*}

\subsection{Volumetric Bag Formulation}
As illustrated in Fig.~\ref{fig:framework}, given a 3D CT volume for patient $i$, we sample $S$ evenly spaced axial slices ($S=48$ for CT-RATE; $S=32$ for COVID-CT and STOIC2021), resize each slice to $224 \times 224$, and pass them through a frozen \texttt{BiomedCLIP ViT-B/16} visual encoder. For each patient, we extract:
\begin{itemize}
    \item \textbf{Global slice embeddings} $G_i \in \mathbb{R}^{S \times D}$ ($D = 512$), obtained from the $\ell_2$-normalized \texttt{[CLS]} output of each slice;
    \item \textbf{Spatial patch tokens} $P_i \in \mathbb{R}^{(S \cdot M) \times D}$ ($M = 14 \times 14 = 196$ patches per slice), obtained by projecting the 196 non-\texttt{CLS} ViT trunk tokens through the frozen visual projection head and $\ell_2$-normalizing each patch token.
\end{itemize}

\subsection{Fixed Medical Concept Prompts and $14 \times 14$ Concept-Query Pooling}
For each target abnormality or class $c \in \{1, \dots, C\}$, we define a fixed pair of clinical prompts $(t_c^+, t_c^-)$ describing the presence and absence of the finding (listed in full for CT-RATE in Table~\ref{tab:prompts}), encoded by the frozen \texttt{PubMedBERT-256} text encoder into $\ell_2$-normalized vectors $q_c^+, q_c^- \in \mathbb{R}^D$, with contrast direction $\Delta q_c = q_c^+ - q_c^-$.

\begin{figure*}[t]
\centering
\includegraphics[width=0.95\textwidth]{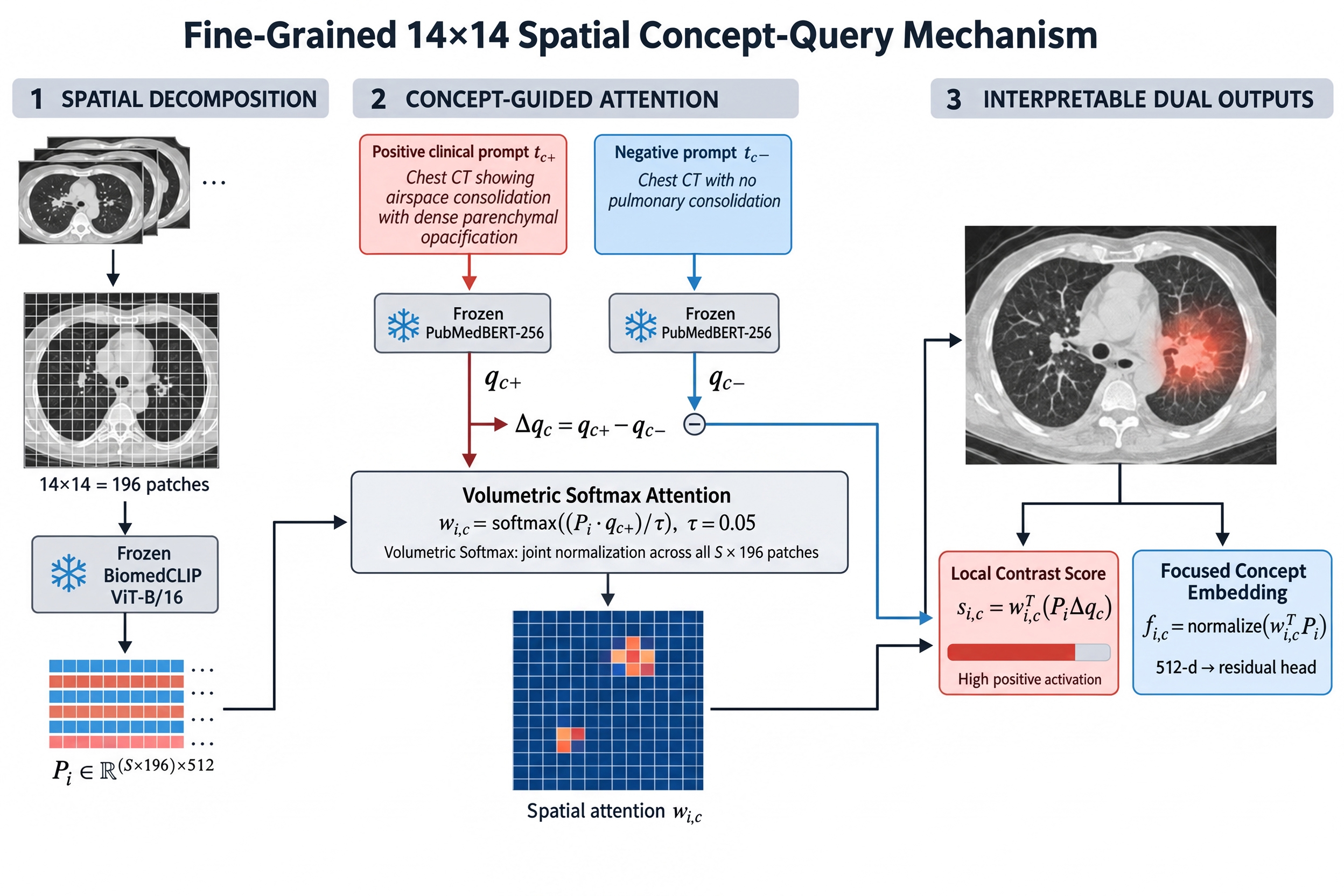}
\caption{Detailed $14 \times 14$ spatial concept-query mechanism: (1) axial slices are decomposed into $S \times 196$ spatial patch tokens $P_i$; (2) frozen \texttt{PubMedBERT-256} encodes fixed clinical prompts $(t_c^+, t_c^-)$, where $q_c^+$ computes volumetric spatial attention $w_{i,c}$ and $\Delta q_c = q_c^+ - q_c^-$ computes dot-product contrast; (3) dual local outputs ($s_{i,c}$ and $f_{i,c}$) capture focal abnormality evidence.}
\label{fig:concept_query}
\end{figure*}

To isolate focal pathology across all $S \cdot M$ spatial patches in the slice-sequence bag (illustrated in Fig.~\ref{fig:concept_query}), we compute concept-specific patch attention weights with temperature $\tau = 0.05$:
\begin{equation}
w_{i,c} = \mathrm{softmax}\!\left(\frac{P_i q_c^+}{\tau}\right) \in \mathbb{R}^{S \cdot M}.
\end{equation}
This yields two local semantic quantities per class $c$:
\begin{align}
f_{i,c} &= \mathrm{normalize}\!\left(w_{i,c}^\top P_i\right) \in \mathbb{R}^D, \\
s_{i,c} &= w_{i,c}^\top (P_i \Delta q_c) \in \mathbb{R}.
\end{align}
Because $w_{i,c}$ is normalized jointly over all $S \times 196$ patches in the volume, a single focal abnormality appearing in only a few slices and a small spatial region can dominate $f_{i,c}$ and $s_{i,c}$ without being diluted by normal slices or background anatomy.

\subsection{Dual-Scale Prior and Zero-Initialized Residual Fusion}
For patient $i$ and class $c$, we fuse global and local pathways additively in logit space:
\begin{equation}
\begin{aligned}
\hat{y}_{i,c} &= \underbrace{\alpha_c^{\mathrm{g}} \left(\frac{1}{S}\sum_{s=1}^S G_{i,s}^\top \Delta q_c\right)}_{g_{\mathrm{prior}}} + \underbrace{\alpha_c^{\mathrm{l}} \, s_{i,c}}_{l_{\mathrm{prior}}} \\
&\quad + \underbrace{\mathrm{MLP}_{\mathrm{g}}\!\left(\mathrm{AttnPool}(G_i)\right)_c}_{g_{\mathrm{res}}} + \underbrace{\langle \mathrm{LN}(f_{i,c}), W_c^{\mathrm{l}} \rangle}_{l_{\mathrm{res}}} + b_c,
\end{aligned}
\end{equation}
where $\alpha^{\mathrm{g}}, \alpha^{\mathrm{l}} \in \mathbb{R}^C$ are learnable per-class scale parameters initialized to $15.0$, $b \in \mathbb{R}^C$ is initialized to $0$, $G_{i,s}^\top \Delta q_c$ is the dot-product contrast against the unnormalized direction $\Delta q_c = q_c^+ - q_c^-$, $\mathrm{AttnPool}(G_i)$ is an attention pooling module (\texttt{Linear(512,128) -> Tanh -> Linear(128,1)}), and both residual heads ($\mathrm{MLP}_{\mathrm{g}}$'s final layer and $W^{\mathrm{l}} \in \mathbb{R}^{C \times D}$) are \textbf{zero-initialized}. Zero initialization ensures that optimization begins smoothly from the calibrated zero-shot dual-scale prior rather than random residual noise, which is critical when training bags are scarce.

\subsection{Optimization and Validation-Tuned Thresholding}
Table~\ref{tab:alg} summarizes the training and inference pipeline. All trainable parameters are optimized for 60 epochs using \texttt{AdamW} ($\mathrm{lr}=10^{-3}$, weight decay $10^{-2}$) with cosine annealing and $\mathrm{BCEWithLogitsLoss}$ with per-class positive weights $\mathrm{clip}(N_{\mathrm{neg}}/N_{\mathrm{pos}}, 1.0, 15.0)$. Checkpoints are selected strictly by internal validation Macro-AUC. For F1 evaluation, per-class decision thresholds are tuned on a grid $[0.15, 0.85]$ using the internal validation split only, never the test set.

\subsection{Design Rationale for Logit-Space Fusion and Zero Initialization}
A common failure mode in multi-branch medical MIL is \textit{branch collapse}, where a high-capacity global branch dominates optimization and leaves the local branch with negligible logit magnitude. By parameterizing our fusion additively in logit space with zero-initialized residual heads ($\mathrm{MLP}_{\mathrm{g}}$ and $W^{\mathrm{l}}$) and calibrated initial prior scales ($\alpha^{\mathrm{g}}=\alpha^{\mathrm{l}}=15.0$), the model preserves the zero-shot ranking structure at epoch~0 and allocates residual capacity only where training bags provide reliable gradient signal. Furthermore, decoupling $f_{i,c}$ (semantic spatial pooling) from $G_i$ (slice-level context) allows $W_c^{\mathrm{l}}$ to refine focal abnormality boundaries without corrupting the holistic thoracic prior.

\begin{table}[t]
\centering
\caption{Training and inference procedure of Local--Global Concept MIL.}
\label{tab:alg}
\footnotesize
\begin{tabular}{p{0.94\columnwidth}}
\toprule
\textbf{Input:} Pre-extracted bags $\{(G_i, P_i, y_i)\}$, frozen text queries $\{q_c^+, \Delta q_c\}_{c=1}^C$, $\tau=0.05$. \\
\midrule
1: \textbf{Precompute} local concept embeddings $f_{i,c}$ and contrast scores $s_{i,c}$ via Eqs.~(1)--(3). \\
2: \textbf{Initialize} $\alpha^{\mathrm{g}}, \alpha^{\mathrm{l}} \leftarrow 15.0$, $b \leftarrow 0$, and zero-initialize $\mathrm{MLP}_{\mathrm{g}}$ output layer and $W^{\mathrm{l}}$. \\
3: \textbf{For} epoch $= 1 \dots 60$ \textbf{do}: \\
4: \quad Compute dual-scale logits $\hat{y}_{i,c}$ via Eq.~(4) on training mini-batches. \\
5: \quad Update trainable parameters via \texttt{AdamW} ($\mathrm{lr}=10^{-3}$, $\mathrm{wd}=10^{-2}$) with cosine LR. \\
6: \quad Evaluate internal validation Macro-AUC; retain best checkpoint $\theta^\star$. \\
7: \textbf{Thresholding:} Tune per-class thresholds $\hat{\gamma}_c \in [0.15, 0.85]$ on internal val using $\theta^\star$. \\
8: \textbf{Output:} Test probabilities $\sigma(\hat{y}_{i,c}(\theta^\star))$ and binary predictions $\mathbb{I}[\sigma(\hat{y}_{i,c}) \ge \hat{\gamma}_c]$. \\
\bottomrule
\end{tabular}
\end{table}

\begin{table*}[t]
\centering
\caption{Complete 18 clinical positive/negative concept prompts used for CT-RATE (encoded via frozen \texttt{PubMedBERT-256}).}
\label{tab:prompts}
\scriptsize
\begin{tabular}{p{3.2cm}p{6.6cm}p{6.6cm}}
\toprule
Abnormality ($c$) & Positive Prompt ($t_c^+$) & Negative Prompt ($t_c^-$) \\
\midrule
Medical material & Chest CT showing medical material, surgical clips, pacemaker, catheter, or prosthetic hardware. & Chest CT with no medical material, no surgical hardware, and no implanted devices. \\
Arterial wall calcification & Chest CT showing aortic or arterial wall calcification with hyperdense calcific plaques. & Chest CT with smooth arterial walls and no arterial wall calcification. \\
Cardiomegaly & Chest CT showing cardiomegaly with an enlarged cardiac silhouette and increased cardiothoracic ratio. & Chest CT with normal heart size and no cardiomegaly. \\
Pericardial effusion & Chest CT showing pericardial effusion with fluid accumulation in the pericardial sac. & Chest CT with no pericardial effusion and a normal pericardium. \\
Coronary artery wall calcification & Chest CT showing coronary artery calcification along the left anterior descending or circumflex arteries. & Chest CT with no coronary artery calcification. \\
Hiatal hernia & Chest CT showing a hiatal hernia with gastric herniation above the diaphragm into the lower mediastinum. & Chest CT with normal gastroesophageal junction and no hiatal hernia. \\
Lymphadenopathy & Chest CT showing mediastinal or hilar lymphadenopathy with enlarged lymph nodes. & Chest CT with normal-sized mediastinal and hilar lymph nodes and no lymphadenopathy. \\
Emphysema & Chest CT showing pulmonary emphysema with centrilobular or paraseptal low-attenuation bullae and parenchymal destruction. & Chest CT with normal lung parenchyma and no emphysema. \\
Atelectasis & Chest CT showing atelectasis with subsegmental or lobar volume loss and linear parenchymal collapse. & Chest CT with well-aerated lungs and no atelectasis. \\
Lung nodule & Chest CT showing pulmonary nodules, focal rounded parenchymal opacities or micronodules. & Chest CT with clear lung fields and no pulmonary nodules. \\
Lung opacity & Chest CT showing patchy lung opacity, ground-glass opacity, or airspace infiltrates. & Chest CT with clear lung parenchyma and no abnormal lung opacity. \\
Pulmonary fibrotic sequela & Chest CT showing pulmonary fibrotic sequelae with reticular scarring, architectural distortion, and fibrotic bands. & Chest CT with no pulmonary fibrosis or fibrotic scarring. \\
Pleural effusion & Chest CT showing pleural effusion with dependent fluid layering in the pleural cavity. & Chest CT with clear pleural spaces and no pleural effusion. \\
Mosaic attenuation pattern & Chest CT showing mosaic attenuation pattern with patchy geographic areas of differing lung parenchymal density. & Chest CT with homogeneous lung attenuation and no mosaic attenuation. \\
Peribronchial thickening & Chest CT showing peribronchial thickening with thickened bronchial walls and cuffing. & Chest CT with normal thin bronchial walls and no peribronchial thickening. \\
Consolidation & Chest CT showing airspace consolidation with dense parenchymal opacification and air bronchograms. & Chest CT with no pulmonary consolidation. \\
Bronchiectasis & Chest CT showing bronchiectasis with abnormally dilated thick-walled bronchi failing to taper. & Chest CT with normal bronchial caliber and no bronchiectasis. \\
Interlobular septal thickening & Chest CT showing interlobular septal thickening with prominent polygonal reticular lines. & Chest CT with no interlobular septal thickening. \\
\bottomrule
\end{tabular}
\end{table*}

\section{Experimental Setup}

\subsection{Datasets and Preprocessing}
Table~\ref{tab:datasets} summarizes the three public 3D chest CT datasets evaluated in this study:
\begin{enumerate}
    \item \textbf{CT-RATE (Primary Multi-Label Benchmark)~\cite{hamamci2024ctrate}:} $3{,}000$ total training patients partitioned into 5 stratified folds ($2{,}400$ fine-tuning pool + $600$ labeled internal validation scans per fold for checkpoint and threshold selection) and $1{,}304$ unique patients forming the patient-deduplicated official validation split, used as our held-out evaluation set across 18 report-derived thoracic abnormalities ($48 \times 224 \times 224$ slices/patient; reused across development ablations). Few-shot budgets of $2\%$ ($48$ patients), $5\%$ ($120$), $10\%$ ($240$), and $20\%$ ($480$) are sampled from the $2{,}400$-patient fine-tuning pool per fold; at $2\%$, rare classes have $1\text{--}3$ training positives per subset (\textit{Pericardial effusion} has $0$ positives in $1/15$ subsets).
    \item \textbf{COVID-CT (Binary Chest CT Benchmark)~\cite{rahimzadeh2021covidct}:} $372$ volumetric chest CT scans ($92$ COVID-19 positive, $280$ negative). The official \texttt{CVPR26-3DCTFMCompetition} release provides a balanced $64$-scan validation split ($32$ positive, $32$ negative) used in zero-shot evaluation; for few-shot MIL, we pool all $372$ scans under 5-fold stratified cross-validation ($25\%$ of each fold's $\approx 298$-scan training split held out as internal validation), computing budgets of $5\%$ ($11$ patients), $10\%$ ($23$), $20\%$ ($45$), and $50\%$ ($112$) on the remaining $\approx 223$-scan fine-tuning pool per fold.
    \item \textbf{STOIC2021 (Retrospective Held-Out Confirmation)~\cite{revel2021stoic}:} From the public STOIC2021 release in \texttt{CVPR26-3DCTFMCompetition}, we sampled 400 training scans (including $\approx 100$ internal validation scans per seed) and evaluated on $397$ of $400$ official validation scans ($239$ positive, $158$ negative; 3 scans---2 positive, 1 negative---were excluded due to transient HTTP 429 download failures). For both COVID-CT and STOIC2021, raw Hounsfield Units were windowed to $[-1000, 400]$ HU with $32$ axial slices/scan, keeping the architecture, prompts, and hyperparameters pre-selected from CT-RATE and COVID-CT. The binary COVID-19 prompts were: $t^+$ = ``\textit{Chest CT showing COVID-19 pneumonia with bilateral peripheral ground-glass opacities and pulmonary consolidation}'' and $t^-$ = ``\textit{Normal chest CT with clear lung parenchyma and no ground-glass opacities or consolidation}''.
\end{enumerate}

\begin{table*}[t]
\centering
\caption{Summary of the three public 3D chest CT datasets and evaluation protocols.}
\label{tab:datasets}
\scriptsize
\begin{tabular}{p{2.3cm}p{2.6cm}p{2.5cm}p{1.2cm}p{3.6cm}p{3.4cm}}
\toprule
Dataset & Task & Train / Eval Scans & Slices ($S$) & Few-Shot Budgets (Patients) & Evaluation Protocol \\
\midrule
CT-RATE~\cite{hamamci2024ctrate} & 18-class multi-label & 3,000 (2,400 pool + 600 val) / 1,304 & 48 & 2\% (48), 5\% (120) & 3 subset seeds $\times$ 5 folds (15 runs) \\
COVID-CT~\cite{rahimzadeh2021covidct} & Binary (92 pos) & 372 (5-fold CV; $\approx$223 pool/fold) & 32 & 5\% (11), 10\% (23), 20\% (45), 50\% (112) & 5-fold stratified CV \\
STOIC2021~\cite{revel2021stoic} & Binary (239/397 pos) & 400 / 397 (of 400) & 32 & 5\% (15), 10\% (30), 20\% (60) & 5 stratified seeds on held-out cohort \\
\bottomrule
\end{tabular}
\end{table*}

\subsection{Baselines, Controlled Ablation Arms, and Complexity}
We compare against MIL baselines adapted to frozen \texttt{BiomedCLIP} 2D slice-sequence bags---\texttt{ABMIL}, \texttt{Transformer-MIL} (2-layer Transformer encoder with \texttt{[CLS]} token, inspired by TransMIL), and \texttt{DSMIL-inspired} dual-stream pooling---mean-pooled \texttt{[CLS]} linear/MLP probes (\texttt{Mean-Linear}, \texttt{Mean-MLP}), as well as bag-adapted VLM baselines: \texttt{CLIP-Adapter (bag-adapted)} and \texttt{Tip-Adapter-F (bag-adapted)} (operating on $\ell_2$-normalized mean-slice bag embeddings with signed $\{-1, +1\}$ cache values). We intentionally do not include \texttt{CT-CLIP}~\cite{hamamci2024ctrate} as a frozen backbone or linear probe on CT-RATE because \texttt{CT-CLIP} was pretrained on the full CT-RATE training volumes and paired radiology reports; probing it on $48$- or $120$-patient splits would introduce target-cohort pretraining leakage and obscure genuine label-scarce adaptation. Using frozen \texttt{BiomedCLIP} avoids target-cohort report leakage while exposing $14 \times 14$ spatial patch tokens across arbitrary 2D slice sequences. For isolated local-branch ablations, we fix the real medical $g_{\mathrm{prior}}$ across all arms and compare: \texttt{global\_only}, \texttt{local\_random\_matched} (random $\mathrm{pos}-\mathrm{neg}$ vectors rescaled per-class to match the $\ell_2$ norm of real $\Delta q_c$), \texttt{local\_shuffled\_medical} (deranged 18-class assignment), and \texttt{local\_uniform\_patch} (uniform mean pooling over the exact same $14 \times 14$ patch tokens). Table~\ref{tab:complexity} compares exact instantiated trainable parameter counts on CT-RATE ($C=18, D=512$). Because \texttt{BiomedCLIP} ($\approx 196$M parameters) remains frozen and cached, each 60-epoch training run of \texttt{Local-Global Concept MIL} updates only $145.1$K ($145{,}097$) parameters.

\begin{table}[t]
\centering
\caption{Exact instantiated trainable parameter counts on CT-RATE ($C=18, D=512$, frozen \texttt{BiomedCLIP} backbone).}
\label{tab:complexity}
\scriptsize
\begin{tabular}{p{4.3cm}cc}
\toprule
Method & Trainable Params & Backbone \\
\midrule
Mean-Linear & 9.2K (9,234) & Frozen \\
Mean-MLP & 69.0K (69,010) & Frozen \\
ABMIL & 76.1K (76,051) & Frozen \\
CLIP-Adapter (bag-adapted) & 131.1K (131,108) & Frozen \\
DSMIL-inspired & 347.8K (347,812) & Frozen \\
Transformer-MIL & 4.22M (4,216,338) & Frozen \\
Tip-Adapter-F (bag-adapted) & $N_{\mathrm{tr}}\cdot 512 + 54$ & Frozen \\
\textbf{Local--Global Concept MIL (Ours)} & \textbf{145.1K (145,097)} & \textbf{Frozen} \\
\bottomrule
\end{tabular}
\end{table}

\subsection{Evaluation Protocol}
Single-run $\mathrm{Mean} \pm \mathrm{SD}$ is used as our primary evaluation metric throughout to assess individual-model consistency across training subsets, while 15-run/5-run probability ensembles and patient-level paired bootstrap CIs are reported as complementary ensemble-level checks. On CT-RATE, we run \textbf{15 paired runs} (3 subset seeds $\{1024, 2024, 3407\} \times 5$ folds) and report both single-run Mean $\pm$ SD and 15-run ensemble performance, run-level paired win rates, ensemble paired bootstrap 95\% confidence intervals (1,000 resamples), and trained-checkpoint masking. On STOIC2021, we run 5 stratified seeds ($\{1024, 2024, 3407, 4096, 5120\}$) and compute patient-level paired bootstrap 95\% confidence intervals on the 397 held-out patients alongside Sensitivity, Specificity, and Balanced Accuracy at $0.5$.

\section{Results and Analysis}

\subsection{Primary Multi-Label Benchmark on CT-RATE}
Table~\ref{tab:ctrate_main} summarizes the 15-run comparison on CT-RATE at $2\%$ ($48$ patients) and $5\%$ ($120$ patients). \texttt{Local-Global Concept MIL} ranks \textbf{first across all three metrics} (Macro-AUC, mAP, and Val-Tuned Macro-F1) among all MIL and VLM-adapter baselines in Table~\ref{tab:ctrate_main} in both regimes. At $2\%$, it outperforms \texttt{DSMIL-inspired} by $+3.18$ AUC points and $+3.07$ mAP points, and outperforms \texttt{CLIP-Adapter (bag-adapted)} by $+2.07$ AUC points and $+3.40$ mAP points. Note that \texttt{Tip-Adapter-F (bag-adapted)} exhibits low Val-F1 ($0.1388\text{--}0.1401$) on sparse 18-class multi-label CT-RATE because its signed $\{-1, +1\}$ cache matrix shifts predicted probabilities below $0.15$.

To examine scaling behavior as more labeled scans become available, Table~\ref{tab:ctrate_scaling} reports 5-fold cross-validation results on CT-RATE at $10\%$ ($240$ patients) and $20\%$ ($480$ patients). \texttt{Local-Global Concept MIL} continues to rank first in mean Macro-AUC, mAP, and F1@0.5 in both regimes; however, consistent with our sample-efficiency analysis, AUC margins over \texttt{DSMIL-inspired} narrow as labeled data grows ($+0.0068$ at $240$ patients; $+0.0013$ at $480$ patients, winning $2/5$ folds), whereas mAP gains remain substantial ($+0.0162$ and $+0.0138$).

\begin{table*}[t]
\centering
\caption{CT-RATE scaling trajectory at $10\%$ ($240$ patients) and $20\%$ ($480$ patients) across 5 folds ($N_{\mathrm{test}}=1{,}304$, F1@0.5).}
\label{tab:ctrate_scaling}
\small
\begin{tabular}{llccc}
\toprule
Train Budget & Method & Test Macro-AUC & Test mAP & Test F1@0.5 \\
\midrule
\multirow{6}{*}{10\% (240 patients)}
 & ABMIL & $0.7455 \pm 0.0047$ & $0.3949 \pm 0.0067$ & $0.4297 \pm 0.0150$ \\
 & Transformer-MIL & $0.7427 \pm 0.0048$ & $0.3891 \pm 0.0079$ & $0.4081 \pm 0.0171$ \\
 & DSMIL-inspired & $0.7516 \pm 0.0055$ & $0.4103 \pm 0.0065$ & $0.4281 \pm 0.0088$ \\
 & CLIP-Adapter (bag-adapted) & $0.7217 \pm 0.0024$ & $0.3607 \pm 0.0061$ & $0.4012 \pm 0.0064$ \\
 & Tip-Adapter-F (bag-adapted) & $0.7062 \pm 0.0017$ & $0.3349 \pm 0.0018$ & $0.0013 \pm 0.0001$ \\
 & \textbf{Local-Global Concept MIL (Ours)} & $\mathbf{0.7584 \pm 0.0047}$ & $\mathbf{0.4265 \pm 0.0063}$ & $\mathbf{0.4367 \pm 0.0057}$ \\
\midrule
\multirow{6}{*}{20\% (480 patients)}
 & ABMIL & $0.7585 \pm 0.0034$ & $0.4105 \pm 0.0064$ & $0.4410 \pm 0.0082$ \\
 & Transformer-MIL & $0.7575 \pm 0.0069$ & $0.4099 \pm 0.0129$ & $0.4231 \pm 0.0096$ \\
 & DSMIL-inspired & $0.7688 \pm 0.0034$ & $0.4306 \pm 0.0070$ & $0.4323 \pm 0.0154$ \\
 & CLIP-Adapter (bag-adapted) & $0.7368 \pm 0.0030$ & $0.3773 \pm 0.0043$ & $0.4094 \pm 0.0025$ \\
 & Tip-Adapter-F (bag-adapted) & $0.7077 \pm 0.0011$ & $0.3376 \pm 0.0005$ & $0.0015 \pm 0.0001$ \\
 & \textbf{Local-Global Concept MIL (Ours)} & $\mathbf{0.7701 \pm 0.0036}$ & $\mathbf{0.4444 \pm 0.0057}$ & $\mathbf{0.4454 \pm 0.0056}$ \\
\bottomrule
\end{tabular}
\end{table*}

\begin{table*}[t]
\centering
\caption{CT-RATE 18-class multi-label results ($N_{\mathrm{test}}=1{,}304$, 15 paired runs: 3 subset seeds $\times$ 5 folds).}
\label{tab:ctrate_main}
\small
\begin{tabular}{llccc}
\toprule
Train Budget & Method & Test Macro-AUC & Test mAP & Val-Tuned Macro-F1 \\
\midrule
\multirow{6}{*}{2\% (48 patients)}
 & ABMIL & $0.6856 \pm 0.0231$ & $0.3443 \pm 0.0199$ & $0.3960 \pm 0.0162$ \\
 & Transformer-MIL & $0.6864 \pm 0.0237$ & $0.3462 \pm 0.0125$ & $0.3966 \pm 0.0153$ \\
 & DSMIL-inspired & $0.6888 \pm 0.0180$ & $0.3485 \pm 0.0138$ & $0.3970 \pm 0.0132$ \\
 & CLIP-Adapter (bag-adapted) & $0.6999 \pm 0.0021$ & $0.3452 \pm 0.0027$ & $0.4058 \pm 0.0052$ \\
 & Tip-Adapter-F (bag-adapted) & $0.7067 \pm 0.0025$ & $0.3352 \pm 0.0023$ & $0.1388 \pm 0.0243$ \\
 & \textbf{Local-Global Concept MIL (Ours)} & $\mathbf{0.7206 \pm 0.0088}$ & $\mathbf{0.3792 \pm 0.0109}$ & $\mathbf{0.4217 \pm 0.0084}$ \\
\midrule
\multirow{6}{*}{5\% (120 patients)}
 & ABMIL & $0.7201 \pm 0.0130$ & $0.3735 \pm 0.0136$ & $0.4212 \pm 0.0090$ \\
 & Transformer-MIL & $0.7233 \pm 0.0103$ & $0.3731 \pm 0.0136$ & $0.4219 \pm 0.0110$ \\
 & DSMIL-inspired & $0.7229 \pm 0.0130$ & $0.3822 \pm 0.0108$ & $0.4215 \pm 0.0104$ \\
 & CLIP-Adapter (bag-adapted) & $0.7085 \pm 0.0029$ & $0.3509 \pm 0.0032$ & $0.4125 \pm 0.0061$ \\
 & Tip-Adapter-F (bag-adapted) & $0.7063 \pm 0.0025$ & $0.3352 \pm 0.0015$ & $0.1401 \pm 0.0154$ \\
 & \textbf{Local-Global Concept MIL (Ours)} & $\mathbf{0.7381 \pm 0.0097}$ & $\mathbf{0.4041 \pm 0.0134}$ & $\mathbf{0.4393 \pm 0.0105}$ \\
\bottomrule
\end{tabular}
\end{table*}

\subsection{Controlled Local-Branch Ablation, Bootstrap CIs, and Per-Class Breakdown}
To examine whether gains stem specifically from the $14 \times 14$ medical concept-query branch rather than global priors or extra parameters, Table~\ref{tab:ctrate_isolated} fixes the real medical $g_{\mathrm{prior}}$ across all five arms and varies only the local branch, while Table~\ref{tab:ctrate_ci} reports the corresponding 15-run ensemble paired bootstrap 95\% confidence intervals.

\begin{table*}[t]
\centering
\caption{CT-RATE isolated local-branch ablation (\texttt{global\_prior} fixed to real medical prompts across all arms, 15 paired runs).}
\label{tab:ctrate_isolated}
\small
\begin{tabular}{llccccc}
\toprule
Budget & Variant & Single AUC & Single mAP & Ens AUC & Ens mAP & \texttt{local\_real} Wins \\
\midrule
\multirow{5}{*}{2\% (48)}
 & \textbf{\texttt{local\_real}} & $\mathbf{0.7206 \pm 0.0088}$ & $\mathbf{0.3792 \pm 0.0109}$ & $\mathbf{0.7389}$ & $\mathbf{0.4000}$ & -- \\
 & \texttt{global\_only} & $0.7122 \pm 0.0080$ & $0.3549 \pm 0.0091$ & $0.7214$ & $0.3628$ & 14/15 \\
 & \texttt{local\_uniform\_patch} & $0.7111 \pm 0.0088$ & $0.3592 \pm 0.0103$ & $0.7334$ & $0.3821$ & \textbf{15/15} \\
 & \texttt{local\_shuffled\_medical} & $0.7077 \pm 0.0090$ & $0.3520 \pm 0.0106$ & $0.7277$ & $0.3704$ & \textbf{15/15} \\
 & \texttt{local\_random\_matched} & $0.7052 \pm 0.0117$ & $0.3542 \pm 0.0113$ & $0.7373$ & $0.3839$ & \textbf{15/15} \\
\midrule
\multirow{5}{*}{5\% (120)}
 & \textbf{\texttt{local\_real}} & $\mathbf{0.7381 \pm 0.0097}$ & $\mathbf{0.4041 \pm 0.0134}$ & $0.7657$ & $\mathbf{0.4378}$ & -- \\
 & \texttt{local\_uniform\_patch} & $0.7330 \pm 0.0122$ & $0.3892 \pm 0.0129$ & $0.7646$ & $0.4272$ & 14/15 \\
 & \texttt{global\_only} & $0.7325 \pm 0.0101$ & $0.3852 \pm 0.0134$ & $0.7565$ & $0.4150$ & 11/15 \\
 & \texttt{local\_random\_matched} & $0.7324 \pm 0.0116$ & $0.3881 \pm 0.0139$ & $\mathbf{0.7698}$ & $0.4338$ & 13/15 \\
 & \texttt{local\_shuffled\_medical} & $0.7283 \pm 0.0118$ & $0.3820 \pm 0.0154$ & $0.7609$ & $0.4173$ & \textbf{15/15} \\
\bottomrule
\end{tabular}
\end{table*}

\begin{table*}[t]
\centering
\caption{CT-RATE 15-run ensemble patient-level paired bootstrap 95\% CIs ($N=1{,}304$) for \texttt{local\_real} vs.\ comparators. Reported $\Delta$AUC and $\Delta$mAP are 1,000-resample bootstrap means, which may differ slightly from unresampled point differences in Table~\ref{tab:ctrate_isolated} due to finite-sample skewness and rounding.}
\label{tab:ctrate_ci}
\small
\begin{tabular}{llcc}
\toprule
Budget & Comparator & Ensemble $\Delta$AUC [95\% CI] & Ensemble $\Delta$mAP [95\% CI] \\
\midrule
\multirow{4}{*}{2\% (48)}
 & vs.\ \texttt{global\_only} & $+0.0174$ [$+0.0131, +0.0213$] & $+0.0370$ [$+0.0307, +0.0433$] \\
 & vs.\ \texttt{local\_random\_matched} & $+0.0015$ [$-0.0021, +0.0050$] & $+0.0158$ [$+0.0108, +0.0209$] \\
 & vs.\ \texttt{local\_shuffled\_medical} & $+0.0111$ [$+0.0068, +0.0152$] & $+0.0290$ [$+0.0224, +0.0358$] \\
 & vs.\ \texttt{local\_uniform\_patch} & $+0.0054$ [$+0.0031, +0.0075$] & $+0.0176$ [$+0.0137, +0.0219$] \\
\midrule
\multirow{4}{*}{5\% (120)}
 & vs.\ \texttt{global\_only} & $+0.0092$ [$+0.0051, +0.0135$] & $+0.0230$ [$+0.0150, +0.0305$] \\
 & vs.\ \texttt{local\_random\_matched} & $-0.0040$ [$-0.0073, -0.0007$] & $+0.0038$ [$-0.0024, +0.0103$] \\
 & vs.\ \texttt{local\_shuffled\_medical} & $+0.0049$ [$+0.0016, +0.0078$] & $+0.0201$ [$+0.0141, +0.0262$] \\
 & vs.\ \texttt{local\_uniform\_patch} & $+0.0010$ [$-0.0015, +0.0034$] & $+0.0106$ [$+0.0061, +0.0152$] \\
\bottomrule
\end{tabular}
\end{table*}

Three key findings emerge: (1) \texttt{local\_real} ranks first in both single-run AUC and mAP at $2\%$ and $5\%$, beating true $14 \times 14$ uniform patch pooling ($15/15$ at $2\%$, $14/15$ at $5\%$) and \texttt{local\_shuffled\_medical} ($15/15$ at both budgets); (2) on \texttt{local\_real}, all four logit terms are active ($|g_{\mathrm{prior}}|=1.31$, $|l_{\mathrm{prior}}|=0.85$, $|g_{\mathrm{res}}|=0.14\text{--}0.26$, $|l_{\mathrm{res}}|=1.74\text{--}1.79$), and masking the local branch in trained checkpoints reduces test AUC monotonically at $2\%$ ($0.7206 \to 0.7078 \to 0.7069 \to 0.7041$, $-0.0165$ or $1.65$ AUC points) and $5\%$ ($0.7381 \to 0.7265 \to 0.7185 \to 0.7184$, $-0.0197$ or $1.97$ AUC points); (3) at $5\%$, while \texttt{local\_real} leads in single-run AUC ($13/15$ wins) and both single-run and ensemble mAP ($0.4041$ / $0.4378$), 15-run probability averaging yields a larger ensemble lift ($\mathrm{Ens}-\mathrm{Single}$) for \texttt{local\_random\_matched} ($+0.0321$ at $2\%$, $+0.0374$ at $5\%$) than for \texttt{local\_real} ($+0.0183$ and $+0.0276$), consistent with the higher inter-run SD of random queries ($0.0117$ vs.\ $0.0088$ at $2\%$; $0.0116$ vs.\ $0.0097$ at $5\%$).

\begin{figure*}[t]
\centering
\includegraphics[width=0.88\textwidth]{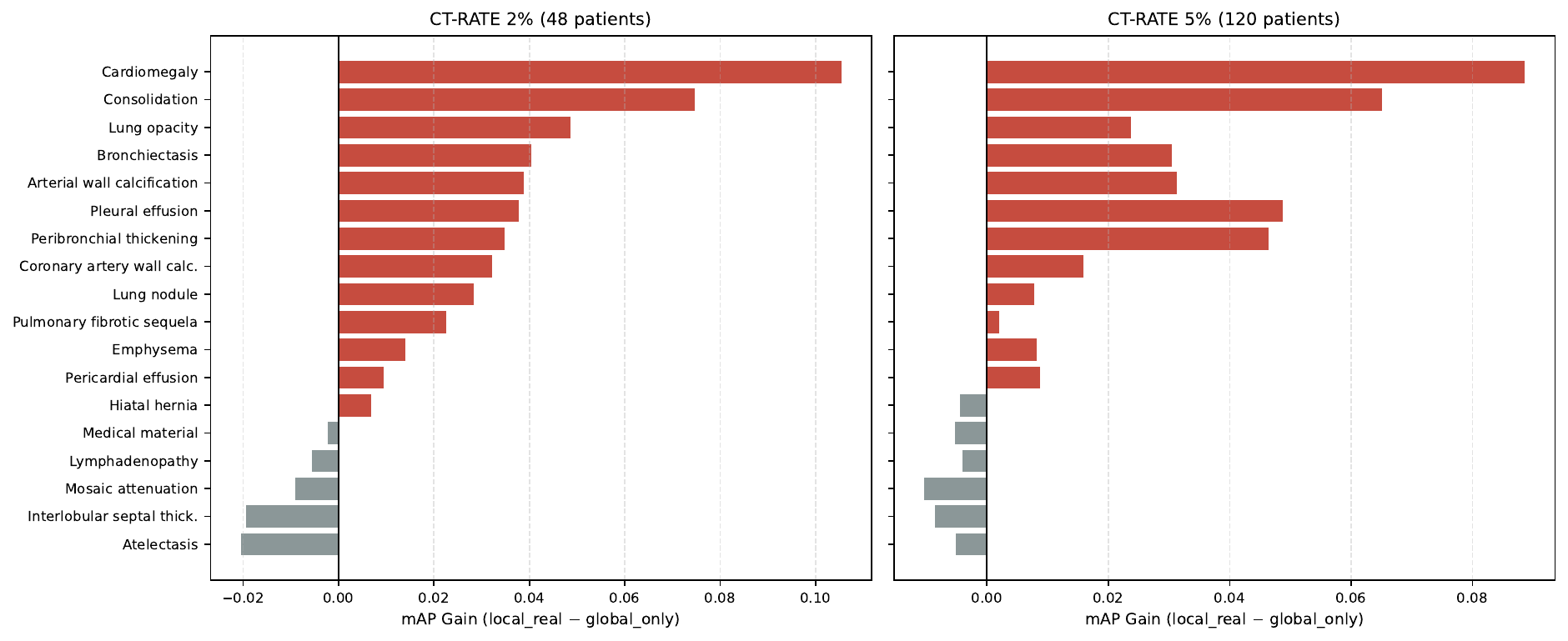}
\caption{Per-abnormality mAP gain (\texttt{local\_real} $-$ \texttt{global\_only}) across all 18 CT-RATE thoracic findings at $2\%$ ($48$ patients) and $5\%$ ($120$ patients), averaged over 15 paired runs.}
\label{fig:per_class}
\end{figure*}

Table~\ref{tab:per_class} and Fig.~\ref{fig:per_class} detail the per-abnormality breakdown across all 18 CT-RATE findings. \texttt{local\_real} improves mAP over \texttt{global\_only} on $13/18$ findings at $2\%$ and $12/18$ at $5\%$, with the strongest gains on \textit{Cardiomegaly} ($+0.1054$ / $+0.0886$), \textit{Consolidation} ($+0.0747$ / $+0.0651$), \textit{Pleural effusion} ($+0.0378$ / $+0.0488$), \textit{Lung opacity} ($+0.0486$ / $+0.0237$), \textit{Bronchiectasis} ($+0.0404$ / $+0.0305$), and \textit{Lung nodule} ($+0.0283$ at $2\%$).

\begin{table*}[t]
\centering
\caption{CT-RATE 18-class per-abnormality breakdown (\texttt{local\_real} vs.\ \texttt{global\_only}, 15-run mean AUC and mAP).}
\label{tab:per_class}
\scriptsize
\begin{tabular}{lrcccccc}
\toprule
 & & \multicolumn{3}{c}{2\% (48 patients)} & \multicolumn{3}{c}{5\% (120 patients)} \\
\cmidrule(lr){3-5} \cmidrule(lr){6-8}
Abnormality & Pos & \texttt{global} AUC / mAP & \texttt{local} AUC / mAP & $\Delta$AUC / $\Delta$mAP & \texttt{global} AUC / mAP & \texttt{local} AUC / mAP & $\Delta$AUC / $\Delta$mAP \\
\midrule
Cardiomegaly & 127 & 0.8775 / 0.3846 & 0.9043 / 0.4900 & $+0.0267$ / $+0.1054$ & 0.8850 / 0.4278 & 0.9069 / 0.5165 & $+0.0219$ / $+0.0886$ \\
Consolidation & 214 & 0.7698 / 0.4105 & 0.8046 / 0.4852 & $+0.0348$ / $+0.0747$ & 0.7874 / 0.4339 & 0.8104 / 0.4990 & $+0.0231$ / $+0.0651$ \\
Lung opacity & 483 & 0.6869 / 0.5542 & 0.7020 / 0.6028 & $+0.0152$ / $+0.0486$ & 0.7215 / 0.6033 & 0.7211 / 0.6270 & $-0.0004$ / $+0.0237$ \\
Bronchiectasis & 134 & 0.5632 / 0.1262 & 0.6049 / 0.1666 & $+0.0418$ / $+0.0404$ & 0.6204 / 0.1723 & 0.6522 / 0.2028 & $+0.0317$ / $+0.0305$ \\
Arterial wall calc. & 346 & 0.7793 / 0.5596 & 0.7976 / 0.5984 & $+0.0183$ / $+0.0389$ & 0.8035 / 0.5866 & 0.8140 / 0.6180 & $+0.0105$ / $+0.0314$ \\
Pleural effusion & 122 & 0.9134 / 0.6765 & 0.9197 / 0.7143 & $+0.0063$ / $+0.0378$ & 0.9141 / 0.6864 & 0.9238 / 0.7352 & $+0.0097$ / $+0.0488$ \\
Peribronchial thick. & 128 & 0.6919 / 0.1836 & 0.7090 / 0.2184 & $+0.0171$ / $+0.0348$ & 0.6854 / 0.2055 & 0.7165 / 0.2519 & $+0.0311$ / $+0.0464$ \\
Coronary artery calc. & 312 & 0.7870 / 0.5095 & 0.7963 / 0.5417 & $+0.0093$ / $+0.0322$ & 0.8045 / 0.5485 & 0.8089 / 0.5644 & $+0.0044$ / $+0.0159$ \\
Lung nodule & 583 & 0.5079 / 0.4467 & 0.5394 / 0.4750 & $+0.0316$ / $+0.0283$ & 0.5797 / 0.5178 & 0.5891 / 0.5257 & $+0.0094$ / $+0.0079$ \\
Pulm. fibrotic sequela & 354 & 0.5667 / 0.3105 & 0.5896 / 0.3330 & $+0.0229$ / $+0.0225$ & 0.6096 / 0.3568 & 0.6114 / 0.3588 & $+0.0019$ / $+0.0020$ \\
Emphysema & 243 & 0.5945 / 0.2445 & 0.5975 / 0.2585 & $+0.0030$ / $+0.0139$ & 0.6335 / 0.2881 & 0.6317 / 0.2964 & $-0.0018$ / $+0.0083$ \\
Pericardial effusion & 72 & 0.7680 / 0.1671 & 0.7673 / 0.1766 & $-0.0007$ / $+0.0095$ & 0.7491 / 0.1690 & 0.7552 / 0.1778 & $+0.0061$ / $+0.0088$ \\
Hiatal hernia & 181 & 0.6454 / 0.1916 & 0.6300 / 0.1984 & $-0.0154$ / $+0.0068$ & 0.6526 / 0.2179 & 0.6410 / 0.2134 & $-0.0116$ / $-0.0045$ \\
Medical material & 106 & 0.7891 / 0.3278 & 0.7775 / 0.3256 & $-0.0116$ / $-0.0022$ & 0.7946 / 0.3481 & 0.7878 / 0.3429 & $-0.0068$ / $-0.0052$ \\
Lymphadenopathy & 321 & 0.6901 / 0.4587 & 0.6851 / 0.4531 & $-0.0050$ / $-0.0056$ & 0.7014 / 0.4589 & 0.6927 / 0.4550 & $-0.0087$ / $-0.0040$ \\
Mosaic attenuation & 117 & 0.7140 / 0.1756 & 0.6943 / 0.1666 & $-0.0197$ / $-0.0090$ & 0.7443 / 0.2165 & 0.7335 / 0.2062 & $-0.0107$ / $-0.0103$ \\
Interlobular septal thick. & 87 & 0.8026 / 0.2610 & 0.7944 / 0.2416 & $-0.0081$ / $-0.0195$ & 0.8033 / 0.2724 & 0.8064 / 0.2639 & $+0.0031$ / $-0.0085$ \\
Atelectasis & 293 & 0.6727 / 0.3998 & 0.6575 / 0.3793 & $-0.0152$ / $-0.0205$ & 0.6951 / 0.4231 & 0.6835 / 0.4181 & $-0.0116$ / $-0.0050$ \\
\bottomrule
\end{tabular}
\end{table*}

\begin{figure*}[t]
\centering
\includegraphics[width=0.98\textwidth]{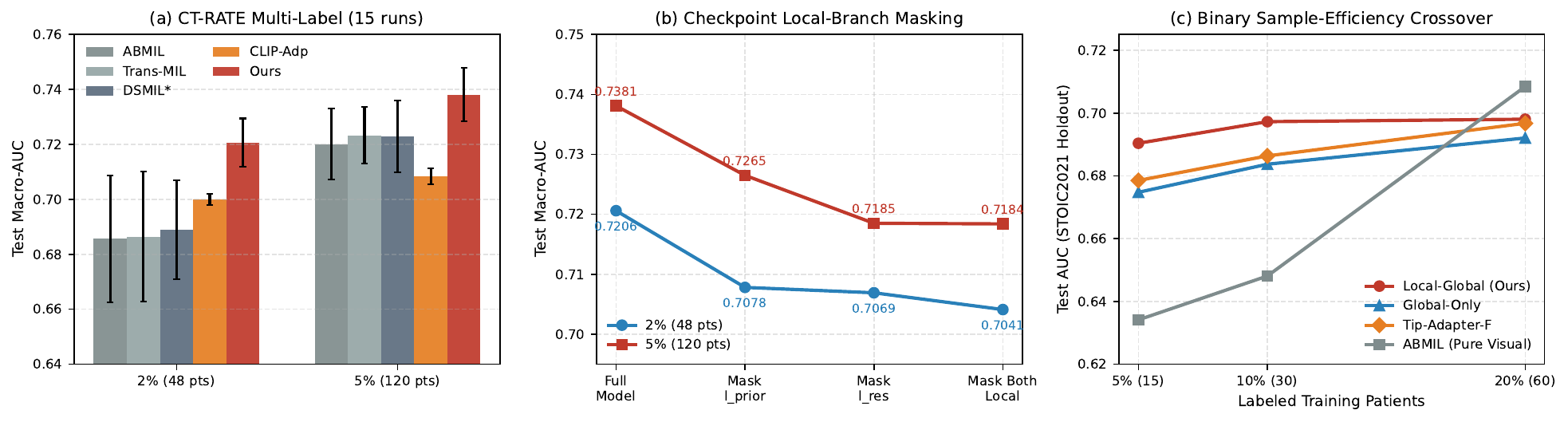}
\caption{(a) CT-RATE 18-class Macro-AUC comparison across 15 paired runs. (b) Monotonic AUC drop under trained-checkpoint local-branch masking on CT-RATE. (c) Binary sample-efficiency crossover on the STOIC2021 holdout cohort ($N=397$).}
\label{fig:main_crossover}
\end{figure*}

Table~\ref{tab:ctrate_comp} further decomposes the local pathway into its individual terms (\texttt{global\_plus\_local\_score} vs.\ \texttt{global\_plus\_local\_res} vs.\ \texttt{local\_global\_full}) under the exact same matched architecture and norm-matched controls (executed in a separate matched-architecture sweep, accounting for minor $\pm 0.002$ run-to-run non-determinism in AUC, mAP, and Val-F1 relative to Table~\ref{tab:ctrate_main}). Adding \texttt{local\_score} alone yields minimal change over \texttt{global\_only} ($0.7106$ vs.\ $0.7123$ at $2\%$), whereas adding the trainable local residual \texttt{local\_res} drives the primary jump ($0.7186$ AUC, $0.3753$ mAP at $2\%$), and combining both in \texttt{local\_global\_full} achieves the best AUC, mAP, and Val-Tuned F1 in both regimes.

\begin{table*}[t]
\centering
\caption{Matched-architecture component ablation on CT-RATE (15 paired runs: 3 subset seeds $\times$ 5 folds).}
\label{tab:ctrate_comp}
\small
\begin{tabular}{llcccc}
\toprule
Budget & Variant & Test Macro-AUC & Test mAP & Val-Tuned F1 & Full Run Wins \\
\midrule
\multirow{7}{*}{2\% (48)}
 & \textbf{\texttt{local\_global\_full}} & $\mathbf{0.7211 \pm 0.0087}$ & $\mathbf{0.3797 \pm 0.0112}$ & $\mathbf{0.4200 \pm 0.0102}$ & -- \\
 & \texttt{global\_plus\_local\_res} & $0.7186 \pm 0.0098$ & $0.3753 \pm 0.0115$ & $0.4153 \pm 0.0101$ & 12/15 \\
 & \texttt{global\_only} & $0.7123 \pm 0.0093$ & $0.3551 \pm 0.0097$ & $0.4139 \pm 0.0102$ & 14/15 \\
 & \texttt{no\_local\_attn\_pool} & $0.7113 \pm 0.0090$ & $0.3613 \pm 0.0097$ & $0.4103 \pm 0.0087$ & \textbf{15/15} \\
 & \texttt{global\_plus\_local\_score} & $0.7106 \pm 0.0036$ & $0.3569 \pm 0.0053$ & $0.4140 \pm 0.0077$ & 13/15 \\
 & \texttt{shuffled\_medical\_query} & $0.6951 \pm 0.0149$ & $0.3393 \pm 0.0145$ & $0.3933 \pm 0.0125$ & \textbf{15/15} \\
 & \texttt{norm\_matched\_random\_query} & $0.6944 \pm 0.0216$ & $0.3465 \pm 0.0157$ & $0.3964 \pm 0.0149$ & \textbf{15/15} \\
\midrule
\multirow{7}{*}{5\% (120)}
 & \textbf{\texttt{local\_global\_full}} & $\mathbf{0.7378 \pm 0.0088}$ & $\mathbf{0.4036 \pm 0.0129}$ & $\mathbf{0.4385 \pm 0.0094}$ & -- \\
 & \texttt{global\_plus\_local\_res} & $0.7378 \pm 0.0108$ & $0.4004 \pm 0.0154$ & $0.4361 \pm 0.0133$ & 8/15 \\
 & \texttt{global\_only} & $0.7321 \pm 0.0113$ & $0.3831 \pm 0.0162$ & $0.4267 \pm 0.0112$ & 12/15 \\
 & \texttt{no\_local\_attn\_pool} & $0.7310 \pm 0.0103$ & $0.3883 \pm 0.0121$ & $0.4294 \pm 0.0108$ & 14/15 \\
 & \texttt{norm\_matched\_random\_query} & $0.7307 \pm 0.0124$ & $0.3851 \pm 0.0111$ & $0.4262 \pm 0.0090$ & 13/15 \\
 & \texttt{global\_plus\_local\_score} & $0.7256 \pm 0.0092$ & $0.3788 \pm 0.0139$ & $0.4252 \pm 0.0082$ & 14/15 \\
 & \texttt{shuffled\_medical\_query} & $0.7229 \pm 0.0136$ & $0.3735 \pm 0.0159$ & $0.4185 \pm 0.0135$ & \textbf{15/15} \\
\bottomrule
\end{tabular}
\end{table*}

\subsection{Four-Branch Logit Attribution and Ensemble Variance Analysis}
To verify that the local branch actively participates in prediction rather than collapsing during training, Table~\ref{tab:logit_attr} reports the mean absolute logit magnitude of each pathway ($|g_{\mathrm{prior}}|$, $|l_{\mathrm{prior}}|$, $|g_{\mathrm{res}}|$, $|l_{\mathrm{res}}|$) on the CT-RATE test set across 15 runs. In \texttt{local\_global\_full}, both local pathways contribute substantially ($|l_{\mathrm{prior}}|=0.85$, $|l_{\mathrm{res}}|=1.74\text{--}1.79$), exceeding the global residual magnitude ($|g_{\mathrm{res}}|=0.14\text{--}0.26$) and directly explaining why masking the local branch at inference reduces Macro-AUC by $0.0165$ ($1.65$ AUC points) at $2\%$ and $0.0197$ ($1.97$ AUC points) at $5\%$.

Table~\ref{tab:logit_attr} also clarifies the single-run vs.\ ensemble nuance observed at $5\%$. When random vectors replace medical prompts (\texttt{norm\_matched\_random\_query}), their near-orthogonality to visual embeddings reduces $|g_{\mathrm{prior}}|$ ($0.26\text{--}0.27$) and $|l_{\mathrm{prior}}|$ ($0.23$) and increases inter-run AUC variance ($\mathrm{SD}=0.0216$ vs.\ $0.0087$ at $2\%$ in Table~\ref{tab:ctrate_comp}). Consequently, random-query models gain more from 15-run probability averaging ($+0.0321$ at $2\%$ and $+0.0374$ at $5\%$ in Table~\ref{tab:ctrate_isolated}) than medical queries ($+0.0183$ and $+0.0276$), consistent with their higher inter-run variance, whereas under our primary single-run evaluation the real medical query outperforms random queries in $15/15$ ($2\%$) and $13/15$ ($5\%$) runs.

\begin{table*}[t]
\centering
\caption{Four-branch mean absolute logit magnitudes on CT-RATE ($N_{\mathrm{test}}=1{,}304$, 15 paired runs).}
\label{tab:logit_attr}
\small
\begin{tabular}{llcccc}
\toprule
Budget & Variant & $|g_{\mathrm{prior}}|$ & $|l_{\mathrm{prior}}|$ & $|g_{\mathrm{res}}|$ & $|l_{\mathrm{res}}|$ \\
\midrule
\multirow{5}{*}{2\% (48)}
 & \texttt{global\_only} & 1.31 & 0.00 & 1.07 & 0.00 \\
 & \texttt{global\_plus\_local\_score} & 1.31 & 0.85 & 1.83 & 0.00 \\
 & \texttt{global\_plus\_local\_res} & 1.31 & 0.00 & 0.20 & 1.11 \\
 & \texttt{local\_global\_full} & 1.31 & 0.85 & 0.14 & 1.79 \\
 & \texttt{norm\_matched\_random\_query} & 0.27 & 0.23 & 0.73 & 0.74 \\
\midrule
\multirow{5}{*}{5\% (120)}
 & \texttt{global\_only} & 1.31 & 0.00 & 1.10 & 0.00 \\
 & \texttt{global\_plus\_local\_score} & 1.31 & 0.85 & 1.69 & 0.00 \\
 & \texttt{global\_plus\_local\_res} & 1.31 & 0.00 & 0.39 & 1.08 \\
 & \texttt{local\_global\_full} & 1.31 & 0.85 & 0.26 & 1.74 \\
 & \texttt{norm\_matched\_random\_query} & 0.26 & 0.23 & 0.89 & 0.78 \\
\bottomrule
\end{tabular}
\end{table*}

\subsection{Binary Chest CT Validation and Sample-Efficiency Crossover}
Tables~\ref{tab:covidct} and~\ref{tab:stoic} report the complete per-method results on \textbf{COVID-CT} (5-fold CV across $5\%$--$50\%$) and \textbf{STOIC2021} (holdout $N=397$ across $5\%$--$20\%$, fixing the real global prior across \texttt{global\_only}, \texttt{local\_random\_matched}, and \texttt{local\_real}).

\begin{table*}[t]
\centering
\caption{COVID-CT 5-fold cross-validation AUC (top) and mAP (bottom) across training budgets ($N=372$, Mean $\pm$ SD).}
\label{tab:covidct}
\small
\begin{tabular}{lcccc}
\toprule
Method & 5\% (11 pts/fold) & 10\% (23 pts/fold) & 20\% (45 pts/fold) & 50\% (112 pts/fold) \\
\midrule
\multicolumn{5}{l}{\textit{Test AUC (Mean $\pm$ SD)}} \\
ABMIL & $0.6836 \pm 0.1074$ & $0.8006 \pm 0.0394$ & $0.8210 \pm 0.0542$ & $\mathbf{0.8829 \pm 0.0681}$ \\
Transformer-MIL & $0.6822 \pm 0.0810$ & $0.7943 \pm 0.0291$ & $\mathbf{0.8556 \pm 0.0396}$ & $0.8515 \pm 0.0936$ \\
DSMIL-inspired & $0.7176 \pm 0.0737$ & $\mathbf{0.8233 \pm 0.0511}$ & $0.8485 \pm 0.0570$ & $0.8718 \pm 0.0617$ \\
CLIP-Adapter (bag-adapted) & $0.7673 \pm 0.0669$ & $0.7960 \pm 0.0699$ & $0.8162 \pm 0.0571$ & $0.8384 \pm 0.0743$ \\
Tip-Adapter-F (bag-adapted) & $0.7832 \pm 0.0844$ & $0.7946 \pm 0.0825$ & $0.8016 \pm 0.0823$ & $0.8042 \pm 0.0830$ \\
\texttt{text\_prior\_fusion} (global-only) & $0.7691 \pm 0.0699$ & $0.8003 \pm 0.0692$ & $0.8140 \pm 0.0541$ & $0.8621 \pm 0.0728$ \\
\texttt{random\_local\_mil} & $0.6316 \pm 0.1010$ & $0.8032 \pm 0.0519$ & $0.8428 \pm 0.0549$ & $0.8800 \pm 0.0675$ \\
\textbf{Local-Global Concept MIL (Ours)} & $\mathbf{0.7918 \pm 0.0766}$ & $0.8089 \pm 0.0645$ & $0.8296 \pm 0.0510$ & $0.8673 \pm 0.0699$ \\
\midrule
\multicolumn{5}{l}{\textit{Test mAP (Mean $\pm$ SD)}} \\
ABMIL & $0.4950 \pm 0.1633$ & $0.6393 \pm 0.1202$ & $0.6675 \pm 0.0821$ & $0.7699 \pm 0.1271$ \\
Transformer-MIL & $0.4368 \pm 0.1363$ & $0.6511 \pm 0.0821$ & $0.7011 \pm 0.1022$ & $0.7220 \pm 0.1341$ \\
DSMIL-inspired & $0.5105 \pm 0.1003$ & $\mathbf{0.6681 \pm 0.1164}$ & $\mathbf{0.7100 \pm 0.1052}$ & $0.7727 \pm 0.1229$ \\
CLIP-Adapter (bag-adapted) & $0.6094 \pm 0.1194$ & $0.6372 \pm 0.1113$ & $0.6632 \pm 0.0893$ & $0.7077 \pm 0.1221$ \\
Tip-Adapter-F (bag-adapted) & $0.6248 \pm 0.1382$ & $0.6268 \pm 0.1311$ & $0.6445 \pm 0.1196$ & $0.6535 \pm 0.1243$ \\
\texttt{text\_prior\_fusion} (global-only) & $0.6094 \pm 0.1188$ & $0.6449 \pm 0.1053$ & $0.6648 \pm 0.0889$ & $0.7444 \pm 0.1277$ \\
\texttt{random\_local\_mil} & $0.4256 \pm 0.1203$ & $0.6396 \pm 0.1040$ & $0.6961 \pm 0.1019$ & $\mathbf{0.7820 \pm 0.1215}$ \\
\textbf{Local-Global Concept MIL (Ours)} & $\mathbf{0.6464 \pm 0.1147}$ & $0.6637 \pm 0.1056$ & $0.6962 \pm 0.0876$ & $0.7535 \pm 0.1253$ \\
\bottomrule
\end{tabular}
\end{table*}

\begin{table*}[t]
\centering
\caption{STOIC2021 external holdout validation ($N=397$, 5 seeds). Clinical metrics at $0.5$ threshold highlight Balanced Accuracy and Specificity.}
\label{tab:stoic}
\small
\begin{tabular}{llcccccc}
\toprule
Budget & Method & Single AUC & Single mAP & Ens AUC & Sens@0.5 & Spec@0.5 & BalAcc@0.5 \\
\midrule
\multirow{8}{*}{5\% (15)}
 & ABMIL & $0.6341 \pm 0.0462$ & $0.7169 \pm 0.0299$ & $0.7217$ & $0.9213$ & $0.1633$ & $0.5423$ \\
 & Transformer-MIL & $0.6693 \pm 0.0208$ & $\mathbf{0.7512 \pm 0.0127}$ & $\mathbf{0.7331}$ & $0.9021$ & $0.2025$ & $0.5523$ \\
 & DSMIL-inspired & $0.6243 \pm 0.0249$ & $0.7067 \pm 0.0198$ & $0.7102$ & -- & -- & -- \\
 & CLIP-Adapter (bag-adapted) & $0.6721 \pm 0.0139$ & $0.7222 \pm 0.0157$ & $0.6841$ & -- & -- & -- \\
 & Tip-Adapter-F (bag-adapted) & $0.6785 \pm 0.0168$ & $0.7316 \pm 0.0169$ & $0.6971$ & $0.8536$ & $0.3570$ & $0.6053$ \\
 & \texttt{global\_only} & $0.6747 \pm 0.0165$ & $0.7239 \pm 0.0182$ & $0.6873$ & $0.8259$ & $0.3848$ & $0.6054$ \\
 & \texttt{local\_random\_matched} & $0.6545 \pm 0.0189$ & $0.7089 \pm 0.0188$ & $0.6770$ & $0.8803$ & $0.2835$ & $0.5819$ \\
 & \textbf{\texttt{local\_real} (Ours)} & $\mathbf{0.6904 \pm 0.0184}$ & $0.7467 \pm 0.0187$ & $0.7025$ & $0.7958$ & $\mathbf{0.4557}$ & $\mathbf{0.6258}$ \\
\midrule
\multirow{8}{*}{10\% (30)}
 & ABMIL & $0.6481 \pm 0.1020$ & $0.7261 \pm 0.0859$ & $\mathbf{0.7329}$ & $0.9130$ & $0.2101$ & $0.5615$ \\
 & Transformer-MIL & $0.6782 \pm 0.0431$ & $0.7502 \pm 0.0332$ & $0.7057$ & $0.7565$ & $0.2962$ & $0.5263$ \\
 & DSMIL-inspired & $0.6506 \pm 0.0616$ & $0.7341 \pm 0.0482$ & $0.6915$ & -- & -- & -- \\
 & CLIP-Adapter (bag-adapted) & $0.6828 \pm 0.0262$ & $0.7340 \pm 0.0261$ & $0.6946$ & -- & -- & -- \\
 & Tip-Adapter-F (bag-adapted) & $0.6863 \pm 0.0196$ & $0.7389 \pm 0.0212$ & $0.6989$ & $0.8703$ & $0.3329$ & $0.6016$ \\
 & \texttt{global\_only} & $0.6837 \pm 0.0276$ & $0.7355 \pm 0.0277$ & $0.6990$ & $0.8126$ & $0.4076$ & $0.6101$ \\
 & \texttt{local\_random\_matched} & $0.6678 \pm 0.0385$ & $0.7278 \pm 0.0409$ & $0.6990$ & $0.8736$ & $0.2975$ & $0.5856$ \\
 & \textbf{\texttt{local\_real} (Ours)} & $\mathbf{0.6972 \pm 0.0200}$ & $\mathbf{0.7554 \pm 0.0216}$ & $0.7073$ & $0.7849$ & $\mathbf{0.4785}$ & $\mathbf{0.6317}$ \\
\midrule
\multirow{6}{*}{20\% (60)}
 & ABMIL & $\mathbf{0.7084 \pm 0.0528}$ & $\mathbf{0.7832 \pm 0.0450}$ & $\mathbf{0.7334}$ & $0.8544$ & $0.3443$ & $0.5993$ \\
 & Transformer-MIL & $0.6918 \pm 0.0681$ & $0.7707 \pm 0.0529$ & $0.7062$ & $0.9406$ & $0.1025$ & $0.5216$ \\
 & Tip-Adapter-F (bag-adapted) & $0.6967 \pm 0.0201$ & $0.7448 \pm 0.0181$ & $0.7088$ & $0.8619$ & $0.3570$ & $0.6094$ \\
 & \texttt{global\_only} & $0.6920 \pm 0.0304$ & $0.7454 \pm 0.0366$ & $0.7236$ & $0.8418$ & $0.4013$ & $0.6216$ \\
 & \texttt{local\_random\_matched} & $0.6787 \pm 0.0428$ & $0.7377 \pm 0.0478$ & $0.7204$ & $0.8686$ & $0.3304$ & $0.5995$ \\
 & \textbf{\texttt{local\_real} (Ours)} & $0.6980 \pm 0.0144$ & $0.7588 \pm 0.0184$ & $0.7182$ & $0.8100$ & $\mathbf{0.4354}$ & $\mathbf{0.6227}$ \\
\bottomrule
\end{tabular}
\end{table*}

On STOIC2021 $5\%$, \texttt{local\_real} achieves the highest single-run mean AUC ($0.6904$, winning $5/5$ runs vs.\ \texttt{global\_only} with ensemble paired 95\% CI $[+0.0034, +0.0279]$ and $5/5$ vs.\ \texttt{local\_random\_matched} with CI $[+0.0115, +0.0414]$), whereas \texttt{Transformer-MIL} attains higher single-run mAP ($0.7512$ vs.\ $0.7467$) and both \texttt{Transformer-MIL} ($0.7331$) and \texttt{ABMIL} ($0.7217$) attain higher 5-run ensemble AUC (vs.\ $0.7025$ for \texttt{local\_real}). At $10\%$, \texttt{local\_real} ranks first in single-run AUC ($0.6972$) and mAP ($0.7554$, $4/5$ wins vs.\ \texttt{global\_only} and \texttt{local\_random\_matched}), while \texttt{ABMIL} reaches higher ensemble AUC ($0.7329$ vs.\ $0.7073$). Moreover, evaluating thresholded clinical discrimination at $0.5$ reveals that pure-image baselines (\texttt{ABMIL}, \texttt{Transformer-MIL}) inflate sensitivity at the cost of very low specificity at $5\%$ ($0.90\text{--}0.92$ sensitivity vs.\ $0.16\text{--}0.20$ specificity), with similar specificity collapse in \texttt{ABMIL} at $10\%$ ($0.9130$ / $0.2101$) and \texttt{Transformer-MIL} at $20\%$ ($0.9406$ / $0.1025$), whereas \texttt{local\_real} achieves the \textbf{highest Balanced Accuracy and Specificity} among all methods with thresholded metrics reported in Table~\ref{tab:stoic} ($0.6258$ / $0.4557$ at $5\%$, $0.6317$ / $0.4785$ at $10\%$, and $0.6227$ / $0.4354$ at $20\%$, vs.\ $0.5423$--$0.5993$ Balanced Accuracy for \texttt{ABMIL}). Across both binary datasets, a clear \textbf{sample-efficiency crossover} emerges (Fig.~\ref{fig:main_crossover}(c)): once training size reaches $\ge 23\text{--}60$ scans for a single binary task, pure-image MIL catches up or surpasses VLM-prior models, whereas on the 18-class CT-RATE task, semantic--spatial fusion remains superior at 48--120 patients.

Table~\ref{tab:stoic_ci} summarizes the patient-level paired bootstrap 95\% confidence intervals on the 397 STOIC2021 holdout patients across all three budgets.

\begin{table*}[t]
\centering
\caption{STOIC2021 5-run ensemble patient-level paired bootstrap 95\% CIs ($N=397$) and single-run win rates for \texttt{local\_real}. Reported $\Delta$AUC and $\Delta$AP are 1,000-resample bootstrap means of the pooled-probability ensemble, which can differ slightly from the point difference of unresampled Ens AUC in Table~\ref{tab:stoic}.}
\label{tab:stoic_ci}
\small
\begin{tabular}{llccc}
\toprule
Budget & Comparator & Ensemble $\Delta$AUC [95\% CI] & Ensemble $\Delta$AP [95\% CI] & Single-Run Wins \\
\midrule
\multirow{4}{*}{5\% (15)}
 & vs.\ \texttt{global\_only} & $+0.0158$ [$+0.0034, +0.0279$] & $+0.0231$ [$+0.0080, +0.0386$] & \textbf{5/5} \\
 & vs.\ \texttt{Tip-Adapter-F} & $+0.0062$ [$-0.0066, +0.0189$] & $+0.0091$ [$-0.0056, +0.0226$] & \textbf{5/5} \\
 & vs.\ \texttt{local\_random\_matched} & $+0.0260$ [$+0.0115, +0.0414$] & $+0.0309$ [$+0.0154, +0.0472$] & \textbf{5/5} \\
 & vs.\ \texttt{ABMIL} & $-0.0173$ [$-0.0514, +0.0197$] & $-0.0168$ [$-0.0583, +0.0269$] & 4/5 \\
\midrule
\multirow{4}{*}{10\% (30)}
 & vs.\ \texttt{global\_only} & $+0.0089$ [$-0.0019, +0.0197$] & $+0.0152$ [$+0.0034, +0.0282$] & 4/5 \\
 & vs.\ \texttt{Tip-Adapter-F} & $+0.0091$ [$-0.0042, +0.0220$] & $+0.0107$ [$-0.0029, +0.0243$] & 4/5 \\
 & vs.\ \texttt{local\_random\_matched} & $+0.0088$ [$-0.0029, +0.0201$] & $+0.0091$ [$-0.0019, +0.0210$] & 4/5 \\
 & vs.\ \texttt{ABMIL} & $-0.0242$ [$-0.0570, +0.0071$] & $-0.0283$ [$-0.0750, +0.0166$] & 4/5 \\
\midrule
\multirow{4}{*}{20\% (60)}
 & vs.\ \texttt{global\_only} & $-0.0048$ [$-0.0174, +0.0084$] & $+0.0071$ [$-0.0066, +0.0204$] & 3/5 \\
 & vs.\ \texttt{Tip-Adapter-F} & $+0.0100$ [$-0.0031, +0.0244$] & $+0.0160$ [$+0.0023, +0.0303$] & 3/5 \\
 & vs.\ \texttt{local\_random\_matched} & $-0.0017$ [$-0.0130, +0.0097$] & $+0.0042$ [$-0.0075, +0.0165$] & 3/5 \\
 & vs.\ \texttt{ABMIL} & $-0.0140$ [$-0.0425, +0.0170$] & $-0.0279$ [$-0.0616, +0.0038$] & 2/5 \\
\bottomrule
\end{tabular}
\end{table*}

\subsection{Exploratory Zero-Shot Pre-Check and Qualitative Visualization}
\begin{figure*}[t]
\centering
\includegraphics[width=0.95\textwidth]{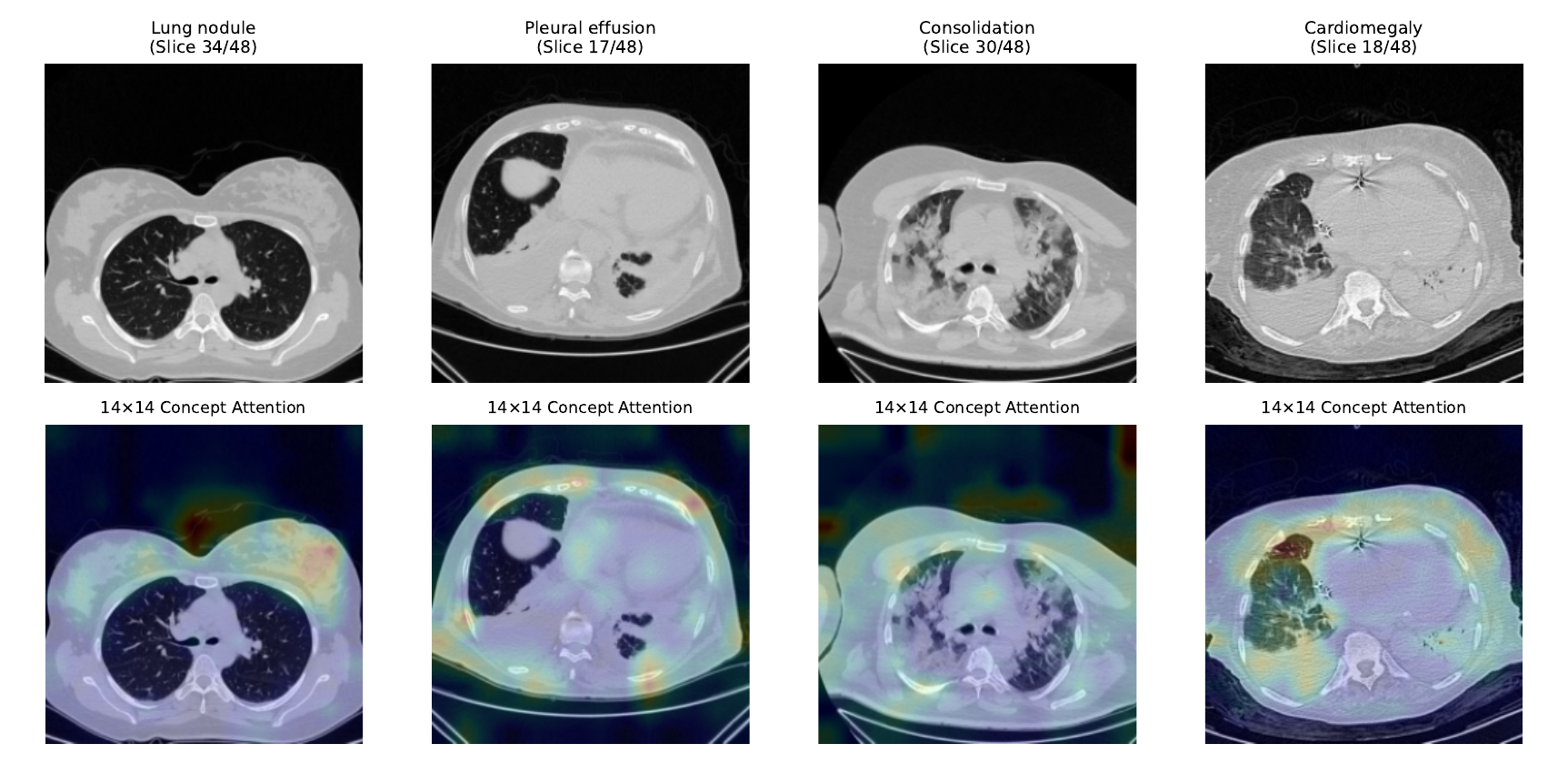}
\caption{Qualitative visualization of frozen \texttt{BiomedCLIP} $14 \times 14$ concept-attention maps $w_{i,c}$ on selected CT-RATE slices (top: axial CT slice; bottom: bilinearly upsampled volumetric softmax attention, per-slice min-max normalized for display, from top-15 positive cases ranked by concept contrast score). Because \texttt{BiomedCLIP} was pretrained at the whole-image level, zero-shot patch attention highlights thoracic structures alongside occasional peripheral tokens, motivating the lightweight trainable residual head $W^{\mathrm{l}}$.}
\label{fig:heatmaps}
\end{figure*}

Table~\ref{tab:zeroshot} summarizes the frozen zero-shot comparison across all three chest CT cohorts. In every case, $14 \times 14$ local concept-query scoring outperforms global slice-mean zero-shot scoring: \textbf{CT-RATE} ($\mathrm{AUC}\ 0.6960$ vs.\ $0.6917$; $\mathrm{mAP}\ 0.3425$ vs.\ $0.3335$), \textbf{COVID-CT} ($N=372$: $\mathrm{AUC}\ 0.7842$ vs.\ $0.7446$; $\mathrm{AP}\ 0.6485$ vs.\ $0.5422$), and \textbf{STOIC2021} ($N=397$: $\mathrm{AUC}\ 0.6931$ vs.\ $0.6580$; $\mathrm{AP}\ 0.7559$ vs.\ $0.7072$). On COVID-CT, \texttt{local\_patch\_concept\_query} also outperforms unweighted \texttt{local\_patch\_mean} ($\mathrm{AUC}\ 0.7842$ vs.\ $0.7619$; $\mathrm{AP}\ 0.6485$ vs.\ $0.5957$). While consistent with our few-shot gains on chest CT, this remains an exploratory heuristic screening indicator rather than a universally validated law. Fig.~\ref{fig:heatmaps} illustrates qualitative $14 \times 14$ concept-attention maps $w_{i,c}$ overlaid on positive CT-RATE test slices.

\begin{table*}[t]
\centering
\caption{Exploratory frozen \texttt{BiomedCLIP} zero-shot pre-check across the three 3D chest CT cohorts.}
\label{tab:zeroshot}
\footnotesize
\begin{tabular}{lcccc}
\toprule
Cohort (Evaluation Set) & Global Slice & Local Patch Mean & Local $14\times 14$ Query & $\Delta$ (Local $-$ Global) \\
\midrule
CT-RATE ($N=1{,}304$, 18 classes) & 0.6917 / 0.3335 & 0.6895 / -- & \textbf{0.6960} / \textbf{0.3425} & $+0.0043$ / $+0.0090$ \\
COVID-CT Val ($N=64$, 32 pos) & 0.7061 / 0.7029 & 0.7422 / 0.7371 & \textbf{0.7432} / \textbf{0.7719} & $+0.0371$ / $+0.0690$ \\
COVID-CT All ($N=372$, 92 pos) & 0.7446 / 0.5422 & 0.7619 / 0.5957 & \textbf{0.7842} / \textbf{0.6485} & $+0.0396$ / $+0.1063$ \\
STOIC2021 Holdout ($N=397$, 239 pos) & 0.6580 / 0.7072 & -- & \textbf{0.6931} / \textbf{0.7559} & $+0.0351$ / $+0.0487$ \\
\bottomrule
\end{tabular}
\end{table*}

\subsection{ROC/PR Discrimination and Probability Calibration}
\begin{figure*}[t]
\centering
\includegraphics[width=0.82\textwidth]{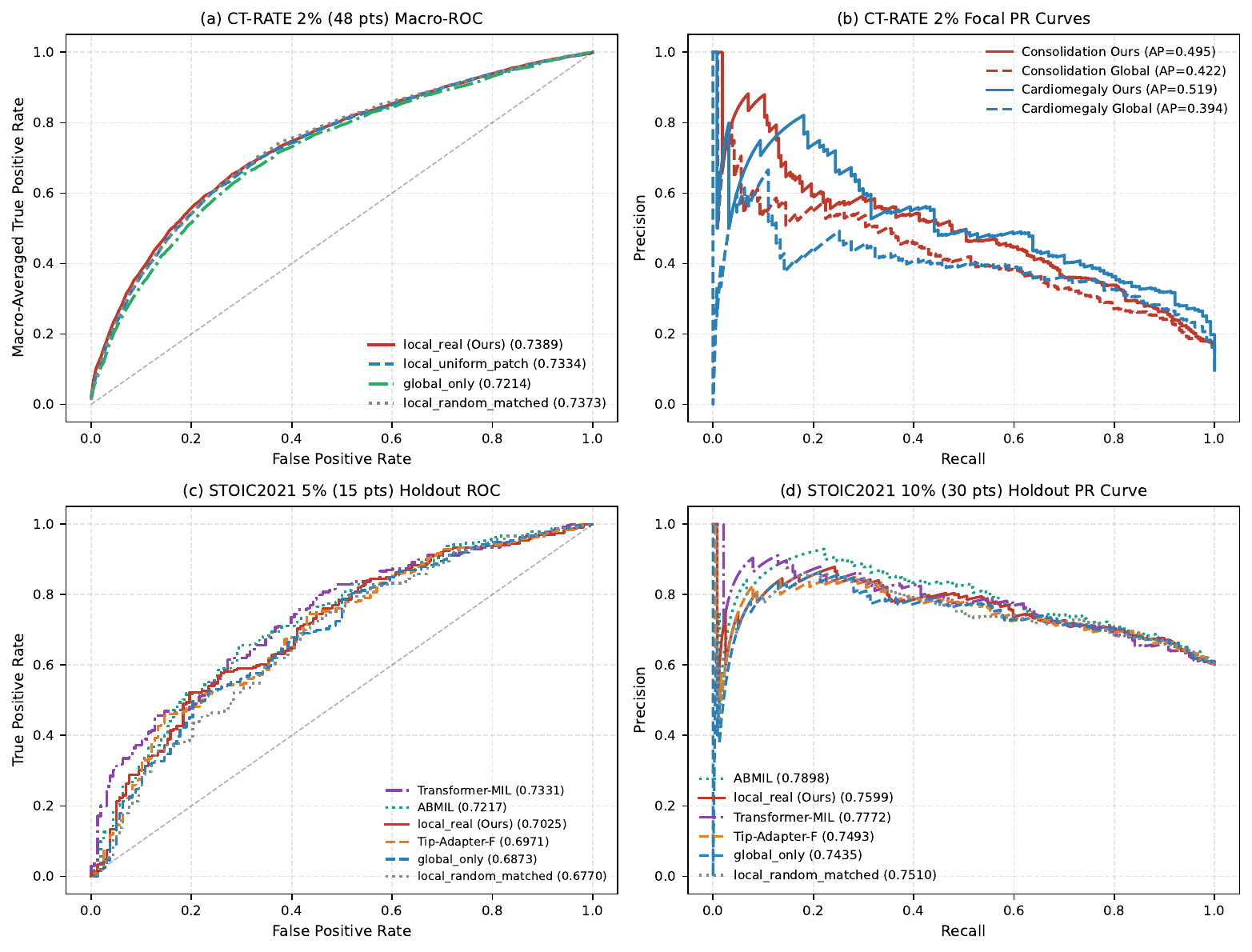}
\caption{Ensemble ROC and Precision--Recall curves: (a) CT-RATE $2\%$ Macro-ROC; (b) CT-RATE $2\%$ focal PR curves for \textit{Consolidation} and \textit{Cardiomegaly}; (c) STOIC2021 $5\%$ holdout ROC; (d) STOIC2021 $10\%$ holdout PR curve.}
\label{fig:roc_pr}
\end{figure*}

Fig.~\ref{fig:roc_pr} visualizes the ensemble ROC and precision--recall (PR) curves on the two fixed held-out evaluation cohorts, CT-RATE ($2\%$, $N=1{,}304$) and STOIC2021 ($5\%$ and $10\%$, $N=397$); \texttt{COVID-CT} is omitted from ensemble curve plotting because it uses 5-fold cross-validation without a single shared held-out cohort. On focal CT-RATE findings such as \textit{Consolidation} ($\mathrm{AP}=0.495$ vs.\ $0.422$) and \textit{Cardiomegaly} ($\mathrm{AP}=0.519$ vs.\ $0.394$), \texttt{local\_real} maintains substantially higher precision across nearly all recall operating points. On STOIC2021 panels (c)--(d), consistent with Table~\ref{tab:stoic}, 5-run probability averaging strongly boosts high-variance pure-image baselines (e.g., \texttt{ABMIL} rises from $0.6341$ single-run AUC to $0.7217$ ensemble AUC at $5\%$, and \texttt{Transformer-MIL} reaches $0.7331$), whereas \texttt{local\_real} remains stronger in single-run AUC at $5\%$ ($0.6904$, beating \texttt{ABMIL} in $4/5$ individual runs) and $10\%$ ($0.6972$), while outperforming \texttt{global\_only} and \texttt{Tip-Adapter-F} on the ensemble curves. Table~\ref{tab:calibration} reports ensemble Brier scores and 10-bin Expected Calibration Error (ECE)~\cite{guo2017calibration}. On STOIC2021, \texttt{local\_real} achieves the lowest Brier score at both $5\%$ ($0.2131$) and $10\%$ ($0.2115$), outperforming \texttt{ABMIL} ($0.2227$ and $0.2196$) and \texttt{global\_only} ($0.2167$ and $0.2131$). On CT-RATE, \texttt{local\_real} lowers both Brier score ($0.1746$ vs.\ $0.1896$ at $2\%$) and ECE ($0.2179$ vs.\ $0.2425$ at $2\%$) relative to \texttt{global\_only}; the residual ECE ($\approx 0.20$) reflects the intentional positive-class up-weighting ($\mathrm{pos\_weight} \in [1, 15]$) used for imbalanced multi-label training (analogous to class-imbalance reweighting strategies~\cite{lin2017focal}), reinforcing the value of validation-tuned decision thresholds.

\begin{table*}[t]
\centering
\caption{Ensemble probability calibration (Brier Score and 10-bin ECE; lower is better) on CT-RATE and STOIC2021.}
\label{tab:calibration}
\footnotesize
\begin{tabular}{lcccc}
\toprule
Method & CT-RATE 2\% & CT-RATE 5\% & STOIC2021 5\% & STOIC2021 10\% \\
\midrule
ABMIL & -- & -- & 0.2227 / 0.0955 & 0.2196 / 0.1055 \\
Tip-Adapter-F & -- & -- & 0.2155 / 0.0508 & 0.2141 / 0.0601 \\
\texttt{global\_only} & 0.1896 / 0.2425 & 0.1735 / 0.2136 & 0.2167 / 0.0495 & 0.2131 / \textbf{0.0399} \\
\texttt{local\_uniform\_patch} & \textbf{0.1726} / \textbf{0.2108} & 0.1673 / 0.2071 & -- & -- \\
\texttt{local\_random\_matched} & 0.1746 / 0.2189 & \textbf{0.1618} / \textbf{0.1973} & 0.2190 / \textbf{0.0444} & 0.2140 / 0.0400 \\
\textbf{\texttt{local\_real} (Ours)} & 0.1746 / 0.2179 & 0.1670 / 0.2080 & \textbf{0.2131} / 0.0660 & \textbf{0.2115} / 0.0568 \\
\bottomrule
\end{tabular}
\end{table*}

\subsection{Multi-Scale Fusion Operator and Simple Probe Comparison}
To examine the role of the fusion operator itself and benchmark against simple global probes, Table~\ref{tab:fusion_op} compares six models on CT-RATE across 15 seed-controlled paired runs: (i) \texttt{mean\_linear} and (ii) \texttt{mean\_mlp} (linear/MLP probes on mean-pooled \texttt{[CLS]} embeddings), (iii) \texttt{feature\_concat\_mlp} (concatenating $1024$-d global--local features into an MLP without logit-space prior anchoring), (iv) \texttt{late\_prob\_fusion} (training separate global-only and local-only models and averaging predicted probabilities), (v) \texttt{gated\_logit\_fusion} (learning a per-class sigmoid gate between global and local logits), and (vi) \texttt{additive\_logit\_ours} (our zero-initialized additive logit fusion). \texttt{additive\_logit\_ours} outperforms \texttt{mean\_linear}, \texttt{mean\_mlp} ($15/15$ runs), and \texttt{feature\_concat\_mlp} ($12/15$ at $2\%$, $14/15$ at $5\%$; $+2.72$ and $+4.37$ mAP points), consistent with logit-space prior anchoring mitigating small-sample overfitting. \texttt{gated\_logit\_fusion} performs nearly identically to \texttt{additive\_logit\_ours}, showing that an extra gating parameter is unnecessary. Meanwhile, \texttt{late\_prob\_fusion} attains slightly higher AUC ($0.7228$ and $0.7427$, winning $10/15$ and $14/15$ runs vs.\ ours) at the cost of training and maintaining two separate models, whereas our unified \texttt{additive\_logit\_ours} achieves higher mAP ($0.3792$ and $0.4041$) in a single $145.1$K-parameter model.

\begin{table*}[t]
\centering
\caption{Comparison of simple mean-pooled probes and multi-scale fusion operators on CT-RATE (15 seed-controlled paired runs: 3 subset seeds $\times$ 5 folds).}
\label{tab:fusion_op}
\small
\begin{tabular}{llcccc}
\toprule
Budget & Fusion Operator / Probe & Test Macro-AUC & Test mAP & Val-Tuned F1 & Ours Run Wins \\
\midrule
\multirow{6}{*}{2\% (48)}
 & \texttt{mean\_linear} & $0.6822 \pm 0.0207$ & $0.3355 \pm 0.0147$ & $0.3590 \pm 0.0125$ & \textbf{15/15} \\
 & \texttt{mean\_mlp} & $0.6847 \pm 0.0214$ & $0.3391 \pm 0.0147$ & $0.3934 \pm 0.0123$ & \textbf{15/15} \\
 & \texttt{feature\_concat\_mlp} & $0.7122 \pm 0.0082$ & $0.3520 \pm 0.0070$ & $0.4151 \pm 0.0083$ & 12/15 \\
 & \texttt{late\_prob\_fusion} & $\mathbf{0.7228 \pm 0.0077}$ & $0.3733 \pm 0.0103$ & $\mathbf{0.4228 \pm 0.0071}$ & 5/15 \\
 & \texttt{gated\_logit\_fusion} & $0.7206 \pm 0.0088$ & $\mathbf{0.3793 \pm 0.0109}$ & $0.4218 \pm 0.0084$ & 8/15 \\
 & \textbf{\texttt{additive\_logit\_ours}} & $0.7206 \pm 0.0088$ & $0.3792 \pm 0.0109$ & $0.4217 \pm 0.0084$ & -- \\
\midrule
\multirow{6}{*}{5\% (120)}
 & \texttt{mean\_linear} & $0.7117 \pm 0.0126$ & $0.3560 \pm 0.0099$ & $0.3974 \pm 0.0133$ & \textbf{15/15} \\
 & \texttt{mean\_mlp} & $0.7199 \pm 0.0120$ & $0.3720 \pm 0.0097$ & $0.4161 \pm 0.0085$ & \textbf{15/15} \\
 & \texttt{feature\_concat\_mlp} & $0.7213 \pm 0.0045$ & $0.3604 \pm 0.0071$ & $0.4216 \pm 0.0069$ & 14/15 \\
 & \texttt{late\_prob\_fusion} & $\mathbf{0.7427 \pm 0.0088}$ & $0.4023 \pm 0.0129$ & $0.4385 \pm 0.0084$ & 1/15 \\
 & \texttt{gated\_logit\_fusion} & $0.7381 \pm 0.0098$ & $\mathbf{0.4041 \pm 0.0134}$ & $\mathbf{0.4393 \pm 0.0108}$ & 7/15 \\
 & \textbf{\texttt{additive\_logit\_ours}} & $0.7381 \pm 0.0097$ & $\mathbf{0.4041 \pm 0.0134}$ & $\mathbf{0.4393 \pm 0.0105}$ & -- \\
\bottomrule
\end{tabular}
\end{table*}

\section{Discussion and Limitations}

\subsection{Practical Decision Guideline}
Based on our empirical findings across multi-label and binary 3D chest CT cohorts, Table~\ref{tab:guideline} provides a practical selection guideline for practitioners operating under different label budgets and task granularities.

\begin{table*}[t]
\centering
\caption{Practical model selection guideline for label-efficient 3D CT MIL.}
\label{tab:guideline}
\small
\begin{tabular}{p{4.8cm}p{4.4cm}p{7.2cm}}
\toprule
Clinical Scenario & Recommended Strategy & Empirical Basis \\
\midrule
Multi-label 3D CT, scarce labels ($48\text{--}120$ pts) & \textbf{Local--Global Concept MIL} & Ranks \#1 on CT-RATE AUC, mAP, Val-F1 (Table~\ref{tab:ctrate_main}) \\
Binary 3D CT, extreme few-shot ($11\text{--}30$ pts) & \textbf{Local--Global Concept MIL} & Ranks \#1 AUC on COVID-CT 5\% and STOIC 5\%/10\% (Tables~\ref{tab:covidct}--\ref{tab:stoic}) \\
Binary 3D CT, moderate labels ($\ge 45\text{--}60$ pts) & \textbf{Pure-Image MIL (ABMIL / Trans-MIL)} & Crosses over in AUC/mAP once visual data suffices (Tables~\ref{tab:covidct}--\ref{tab:stoic}) \\
\bottomrule
\end{tabular}
\end{table*}

\subsection{Implications for Volumetric Multimodal Fusion and Clinical Triage}
A broader lesson from our experiments concerns the scale required for medical vision--language alignment. Training volumetric contrastive models from scratch on small or medium-sized clinical cohorts often lacks sufficient image--text diversity to yield consistent gains over visual baselines. By contrast, freezing a foundation model pretrained on millions of biomedical pairs (\texttt{BiomedCLIP} on \texttt{PMC-15M}) and pairing it with $14 \times 14$ spatial concept querying provides a stable, low-variance semantic scaffold when labeled 3D scans are scarce, without requiring patient-level reports.

From a clinical deployment perspective, decoupling feature extraction from lightweight head training ($145.1$K trainable parameters) offers two practical advantages for hospital triage: (1) new disease concepts or updated clinical prompt templates can be evaluated rapidly in zero-shot or few-shot regimes without re-training the 196M-parameter backbone, and (2) the explicit four-branch decomposition ($g_{\mathrm{prior}}, l_{\mathrm{prior}}, g_{\mathrm{res}}, l_{\mathrm{res}}$) enables post-hoc auditing of whether predictions rely on global anatomical priors, local spatial concept evidence, or learned visual residuals. Nevertheless, clinical integration still requires prospective multi-center calibration, explicit operating-point selection tailored to local disease prevalence, and radiologist oversight.

\subsection{Limitations and Future Work}
\begin{enumerate}
    \item \textbf{Pretraining Overlap:} \texttt{BiomedCLIP} was pretrained on \texttt{PMC-15M}; potential overlap between public chest CT benchmarks and biomedical literature figures cannot be fully excluded.
    \item \textbf{Label Provenance, Validation Pool, and Prevalence:} CT-RATE labels are report-derived predicted labels rather than independent multi-reader radiologist consensus, and the $1{,}304$-patient held-out evaluation set (the patient-deduplicated official validation split) was reused across ablations. Moreover, few-shot training ($48\text{--}120$ scans) relies on a larger labeled internal validation fold ($\approx 600$ scans on CT-RATE, $\approx 100$ on STOIC2021) for checkpoint selection and threshold tuning. On STOIC2021 ($239/397 = 60.2\%$ positive), predicting all cases as positive already yields $\mathrm{F1} \approx 0.7516$, underscoring why Balanced Accuracy, Specificity, AUC, and mAP provide more informative discrimination metrics than F1 alone.
    \item \textbf{Scope of Spatial Localization:} Our checkpoint masking and isolated ablations provide intervention-based evidence for the contribution of the $14 \times 14$ local branch to bag-level classification, without claiming voxel-level segmentation or radiologist-verified lesion localization. Future work will explore denser volumetric sampling ($>48$ slices) and radiologist-annotated bounding-box evaluation.
\end{enumerate}

\section{Conclusion}
We presented \textbf{Local--Global Concept MIL}, a fixed medical text prior-guided local--global visual feature fusion framework for label-efficient 3D chest CT diagnosis. By querying $14 \times 14$ spatial patch tokens with fixed clinical concept prompts and fusing them with global slice priors and zero-initialized residuals, our method achieves strong few-shot performance across MIL and VLM-adapter baselines on multi-label CT-RATE ($2\%$ and $5\%$), extreme few-shot COVID-CT ($5\%$), and retrospective held-out STOIC2021 ($5\%$ and $10\%$), while transparently characterizing its sample-efficiency boundary against pure-image MIL.

\section*{CRediT Authorship Contribution Statement}
\textbf{Kai Hu:} Conceptualization, Methodology, Software, Validation, Formal analysis, Writing -- original draft, Writing -- review \& editing, Supervision. \textbf{Ruying Zhu:} Validation (clinical concept and terminology review), Investigation (clinical triage interpretation), Writing -- review \& editing.

\section*{Declaration of Competing Interest}
The authors declare that they have no known competing financial interests or personal relationships that could have appeared to influence the work reported in this paper.

\section*{Data Availability}
All experiments were conducted on publicly available 3D chest CT datasets: CT-RATE, COVID-CT, and STOIC2021. Source code is available at \url{https://github.com/hukaiwlw/LocalGlobal-Concept-MIL}, and pre-extracted \texttt{BiomedCLIP} feature caches and patient-level predictions are available at \url{https://huggingface.co/datasets/jikehukai/LocalGlobal-Concept-MIL-Artifacts}.

\bibliographystyle{elsarticle-num}
\bibliography{references}

@inproceedings{ilse2018abmil,
  title={Attention-based deep multiple instance learning},
  author={Ilse, Maximilian and Tomczak, Jakub and Welling, Max},
  booktitle={International Conference on Machine Learning (ICML)},
  pages={2127--2136},
  year={2018}
}

@article{lu2021clam,
  title={Data-efficient and weakly supervised computational pathology on whole-slide images},
  author={Lu, Ming Y and Williamson, Drew FK and Chen, Tiffany Y and Chen, Richard J and Barbieri, Matteo and Mahmood, Faisal},
  journal={Nature Biomedical Engineering},
  volume={5},
  number={6},
  pages={555--570},
  year={2021}
}

@inproceedings{shao2021transmil,
  title={TransMIL: Transformer based correlated multiple instance learning for whole slide image classification},
  author={Shao, Zhuchen and Bian, Hao and Chen, Yang and Wang, Yifeng and Zhang, Jian and Ji, Xiangyang and Zhang, Yongbing},
  booktitle={Advances in Neural Information Processing Systems (NeurIPS)},
  volume={34},
  pages={2136--2147},
  year={2021}
}

@inproceedings{li2021dsmil,
  title={Dual-stream multiple instance learning network for whole slide image classification with self-supervised contrastive learning},
  author={Li, Bin and Li, Yin and Eliceiri, Kevin W},
  booktitle={IEEE/CVF Conference on Computer Vision and Pattern Recognition (CVPR)},
  pages={14318--14328},
  year={2021}
}

@inproceedings{zhang2022dtfd,
  title={DTFD-MIL: Double-tier feature distillation multiple instance learning for histopathology whole slide image classification},
  author={Zhang, Hongrun and Meng, Yanda and Zhao, Yitian and Qiao, Yihong and Yang, Xiaoyun and Coupland, Sarah E and Zheng, Yalin},
  booktitle={IEEE/CVF Conference on Computer Vision and Pattern Recognition (CVPR)},
  pages={18802--18812},
  year={2022}
}

@inproceedings{radford2021clip,
  title={Learning transferable visual models from natural language supervision},
  author={Radford, Alec and Kim, Jong Wook and Hallacy, Chris and Ramesh, Aditya and Goh, Gabriel and Agarwal, Sandhini and Sastry, Girish and Askell, Amanda and Mishkin, Pamela and Clark, Jack and others},
  booktitle={International Conference on Machine Learning (ICML)},
  pages={8748--8763},
  year={2021}
}

@article{zhang2025biomedclip,
  title={A multimodal biomedical foundation model trained from fifteen million image--text pairs},
  author={Zhang, Sheng and Xu, Yanbo and Usuyama, Naoto and Xu, Hanwen and Bagga, Jaspreet and Tinn, Robert and Preston, Sam and Rao, Rajesh and Wei, Mu and Valluri, Naveen and others},
  journal={NEJM AI},
  volume={2},
  number={1},
  year={2025}
}

@inproceedings{wang2022medclip,
  title={MedCLIP: Contrastive learning from unpaired medical images and text},
  author={Wang, Zifeng and Wu, Zhenbang and Agarwal, Dinesh and Sun, Jimeng},
  booktitle={Conference on Empirical Methods in Natural Language Processing (EMNLP)},
  pages={3876--3887},
  year={2022}
}

@inproceedings{eslami2023pubmedclip,
  title={PubMedCLIP: How much does CLIP benefit visual question answering in the medical domain?},
  author={Eslami, Sedigheh and Meinel, Christoph and de Melo, Gerard},
  booktitle={Findings of the Association for Computational Linguistics (EACL)},
  pages={1181--1193},
  year={2023}
}

@article{hamamci2024ctrate,
  title={Developing generalist foundation models from a multimodal dataset for 3D computed tomography},
  author={Hamamci, Ibrahim Ethem and Er, Sezgin and Almas, Furkan and Simsek, Ayse Gulnihan and Esirgun, Sevval Nil and Dogan, Irem and Dasdelen, Muhammed Furkan and Wittmann, Bastian and Simsar, Enis and Simsar, Mehmet and others},
  journal={Nature Biomedical Engineering},
  volume={10},
  pages={1610--1628},
  year={2026}
}

@article{blankemeier2024merlin,
  title={Merlin: a computed tomography vision--language foundation model and dataset},
  author={Blankemeier, Louis and Cohen, Joseph Paul and Kumar, Ashwin and Van Veen, Dave and Gardezi, Syed Jamal Safdar and Paschali, Magdalini and Chen, Zhihong and Delbrouck, Jean-Benoit and Reis, Eduardo and Truyts, Cesar and others},
  journal={Nature},
  volume={652},
  number={8112},
  pages={1318--1328},
  year={2026}
}

@article{zhou2022coop,
  title={Learning to prompt for vision-language models},
  author={Zhou, Kaiyang and Yang, Jingkang and Loy, Chen Change and Liu, Ziwei},
  journal={International Journal of Computer Vision},
  volume={130},
  number={9},
  pages={2337--2348},
  year={2022}
}

@inproceedings{zhou2022cocoop,
  title={Conditional prompt learning for vision-language models},
  author={Zhou, Kaiyang and Yang, Jingkang and Loy, Chen Change and Liu, Ziwei},
  booktitle={IEEE/CVF Conference on Computer Vision and Pattern Recognition (CVPR)},
  pages={16816--16825},
  year={2022}
}

@article{gao2024clipadapter,
  title={CLIP-Adapter: Better vision-language models with feature adapters},
  author={Gao, Peng and Geng, Shijie and Zhang, Renrui and Ma, Teli and Fang, Rongyao and Zhang, Yongfeng and Li, Hongsheng and Qiao, Yu},
  journal={International Journal of Computer Vision},
  volume={132},
  number={2},
  pages={581--595},
  year={2024}
}

@inproceedings{zhang2022tipadapter,
  title={Tip-Adapter: Training-free adaption of CLIP for few-shot classification},
  author={Zhang, Renrui and Zhang, Wei and Fang, Rongyao and Gao, Peng and Li, Kunchang and Dai, Jifeng and Qiao, Yu and Li, Hongsheng},
  booktitle={European Conference on Computer Vision (ECCV)},
  pages={493--510},
  year={2022}
}

@inproceedings{yu2023taskres,
  title={Task residual for tuning vision-language models},
  author={Yu, Tao and Lu, Zhihe and Jin, Xin and Chen, Zhibo and Wang, Xinchao},
  booktitle={IEEE/CVF Conference on Computer Vision and Pattern Recognition (CVPR)},
  pages={10899--10909},
  year={2023}
}

@inproceedings{koh2020cbm,
  title={Concept bottleneck models},
  author={Koh, Pang Wei and Nguyen, Thao and Tang, Yew Siang and Mussmann, Stephen and Pierson, Emma and Kim, Been and Liang, Percy},
  booktitle={International Conference on Machine Learning (ICML)},
  pages={5338--5348},
  year={2020}
}

@inproceedings{oikarinen2023lfcbm,
  title={Label-free concept bottleneck models},
  author={Oikarinen, Tuomas and Das, Subhro and Nguyen, Lam M and Weng, Tsui-Wei},
  booktitle={International Conference on Learning Representations (ICLR)},
  year={2023}
}

@article{rahimzadeh2021covidct,
  title={A fully automated deep learning-based network for detecting COVID-19 from a new and large lung CT scan dataset},
  author={Rahimzadeh, Mohammad and Attar, Abolfazl and Sakhaei, Seyed Mohammad},
  journal={Biomedical Signal Processing and Control},
  volume={68},
  pages={102588},
  year={2021}
}

@article{revel2021stoic,
  title={Study of thoracic CT in COVID-19: the STOIC project},
  author={Revel, Marie-Pierre and others},
  journal={Radiology},
  volume={301},
  number={1},
  pages={E361--E370},
  year={2021}
}

@article{campanella2019clinical,
  title={Clinical-grade computational pathology using weakly supervised deep learning on whole slide images},
  author={Campanella, Gabriele and others},
  journal={Nature Medicine},
  volume={25},
  number={8},
  pages={1301--1309},
  year={2019}
}

@article{carbonneau2018mil,
  title={Multiple instance learning: A survey of problem characteristics and applications},
  author={Carbonneau, Marc-Antoine and Cheplygina, Veronika and Granger, Eric and Gagnon, Ghyslain},
  journal={Pattern Recognition},
  volume={77},
  pages={329--353},
  year={2018}
}

@inproceedings{chen2022hipt,
  title={Scaling vision transformers to gigapixel images via hierarchical self-supervised learning},
  author={Chen, Richard J and others},
  booktitle={IEEE/CVF Conference on Computer Vision and Pattern Recognition (CVPR)},
  pages={16144--16155},
  year={2022}
}

@inproceedings{javed2022additive,
  title={Additive MIL: Intrinsically interpretable multiple instance learning for pathology},
  author={Javed, Syed Ashar and others},
  booktitle={Advances in Neural Information Processing Systems (NeurIPS)},
  volume={35},
  pages={20689--20702},
  year={2022}
}

@inproceedings{zhang2022convirt,
  title={Contrastive learning of medical visual representations from paired images and text},
  author={Zhang, Yuhao and Jiang, Hang and Miura, Yasuhide and Manning, Christopher D and Langlotz, Curtis P},
  booktitle={Machine Learning for Healthcare Conference (MLHC)},
  pages={2--25},
  year={2022}
}

@inproceedings{huang2021gloria,
  title={GLoRIA: A multimodal global-local representation learning framework for label-efficient medical image recognition},
  author={Huang, Shih-Cheng and Shen, Liyue and Lungren, Matthew P and Yeung, Serena},
  booktitle={IEEE/CVF International Conference on Computer Vision (ICCV)},
  pages={3942--3951},
  year={2021}
}

@article{tiu2022chexzero,
  title={Expert-level detection of pathologies from unannotated chest X-ray images via self-supervised learning},
  author={Tiu, Ekin and Talius, Ellie and Patel, Pujan and Langlotz, Curtis P and Ng, Andrew Y and Rajpurkar, Pranav},
  journal={Nature Biomedical Engineering},
  volume={6},
  number={12},
  pages={1399--1406},
  year={2022}
}

@inproceedings{wang2022mgca,
  title={Multi-granularity cross-modal alignment for generalized medical visual representation learning},
  author={Wang, Fuying and Zhou, Yuyin and Wang, Shujun and Vardhanabhuti, Varut and Yu, Lequan},
  booktitle={Advances in Neural Information Processing Systems (NeurIPS)},
  volume={35},
  pages={33536--33549},
  year={2022}
}

@inproceedings{wu2023medklip,
  title={MedKLIP: Medical knowledge enhanced language-image pre-training for X-ray diagnosis},
  author={Wu, Chaoyi and Zhang, Xiaoman and Zhang, Ya and Wang, Yanfeng and Xie, Weidi},
  booktitle={IEEE/CVF International Conference on Computer Vision (ICCV)},
  pages={21372--21383},
  year={2023}
}

@inproceedings{khattak2023maple,
  title={MaPLe: Multi-modal prompt learning},
  author={Khattak, Muhammad Uzair and Rasheed, Hanoona and Maaz, Muhammad and Khan, Salman and Khan, Fahad Shahbaz},
  booktitle={IEEE/CVF Conference on Computer Vision and Pattern Recognition (CVPR)},
  pages={19113--19122},
  year={2023}
}

@inproceedings{silva2024closer,
  title={A closer look at the few-shot adaptation of large vision-language models},
  author={Silva-Rodr{\'\i}guez, Julio and Hajimiri, Sina and Ben Ayed, Ismail and Dolz, Jose},
  booktitle={IEEE/CVF Conference on Computer Vision and Pattern Recognition (CVPR)},
  pages={23681--23690},
  year={2024}
}

@inproceedings{guo2017calibration,
  title={On calibration of modern neural networks},
  author={Guo, Chuan and Pleiss, Geoff and Sun, Yu and Weinberger, Kilian Q},
  booktitle={International Conference on Machine Learning (ICML)},
  pages={1321--1330},
  year={2017}
}

@inproceedings{lin2017focal,
  title={Focal loss for dense object detection},
  author={Lin, Tsung-Yi and Goyal, Priya and Girshick, Ross and He, Kaiming and Doll{\'a}r, Piotr},
  booktitle={IEEE International Conference on Computer Vision (ICCV)},
  pages={2980--2988},
  year={2017}
}

@inproceedings{selvaraju2017gradcam,
  title={Grad-CAM: Visual explanations from deep networks via gradient-based localization},
  author={Selvaraju, Ramprasaath R and Cogswell, Michael and Das, Abhishek and Vedantam, Ramakrishna and Parikh, Devi and Batra, Dhruv},
  booktitle={IEEE International Conference on Computer Vision (ICCV)},
  pages={618--626},
  year={2017}
}

\end{document}